\documentclass[11pt,a4paper,oneside]{report}
\pdfoutput=1
\usepackage[T1]{fontenc}
\usepackage[utf8]{inputenc}
\usepackage{lmodern}
\usepackage[margin=1in]{geometry}
\usepackage{amsmath,amssymb,amsthm,mathtools}
\usepackage{booktabs}
\usepackage{graphicx}
\usepackage{tabularx}
\usepackage{float}
\usepackage{enumitem}
\usepackage{microtype}
\usepackage[numbers,sort&compress]{natbib}
\usepackage[colorlinks=true,linkcolor=black,urlcolor=blue,citecolor=black]{hyperref}

\newtheorem{theorem}{Theorem}[chapter]
\newtheorem{proposition}[theorem]{Proposition}
\newtheorem{lemma}[theorem]{Lemma}
\newtheorem{corollary}[theorem]{Corollary}
\theoremstyle{remark}
\newtheorem{remark}[theorem]{Remark}

\newcommand{\cH}{\mathcal{H}}
\newcommand{\cL}{\mathcal{L}}
\newcommand{\R}{\mathbb{R}}
\newcommand{\E}{\mathbb{E}}
\newcommand{\MMD}{\mathrm{MMD}}
\newcommand{\dL}{d_{\cL}}
\newcommand{\rhoL}{\rho_{\cL}}
\newcommand{\pL}{p_{\cL}}
\newcommand{\kL}{k_{\cL}}
\newcommand{\dist}{\operatorname{dist}}
\newcommand{\diam}{\operatorname{diam}}
\newcommand{\norm}[1]{\lVert #1\rVert}
\newcommand{\ip}[2]{\langle #1,#2\rangle}

\newcommand{\doi}[1]{\href{https://doi.org/#1}{doi:\detokenize{#1}}}

\setlist{itemsep=2pt,topsep=4pt}
\newcolumntype{Y}{>{\raggedright\arraybackslash}X}

\title{A fixed-landmark approximation of the maximum mean discrepancy:\\ guarantees and position among MMD estimators\\[0.6em]
\large A follow-up to ``Network traffic fingerprinting based on approximated kernel two-sample test''}
\author{Jan Kohout}
\date{December 2026}

\begin{document}
\maketitle

\begin{abstract}
\noindent This report is a follow-up study to the paper of Kohout and Pevn\'y~\cite{kohout2018amrep}, which introduced
an approximation of the maximum mean discrepancy (MMD) under the name AMRep and used it to fingerprint network
traffic. The report was prepared with the help of the AI system Claude. The approximation replaces the MMD between
two samples by the Euclidean distance between two fixed-length vectors, one per sample: the kernel mean embedding of
each sample is projected onto the span of the kernel functions at a set of landmark points that is fixed in advance
and shared by all samples. The original paper was concerned with network traffic only. This report treats AMRep as a
general-purpose approximation of MMD, studies its theoretical properties and supplies what the original paper left
open. It
proves that the approximation is a lower bound on MMD with an exact error identity, a computable per-sample
certificate and a sharp a priori bound for landmarks that form an $\varepsilon$-cover. It shows which properties of
MMD the approximation keeps, what replaces the i.i.d.\ assumption, and why the biased estimate is the right one for
nearest-neighbour search. It places the construction among the other estimators and approximations of MMD by cost,
error statement and parameters, and it compares it with other embeddings of samples on synthetic data and on
thirteen public data sets. The conclusions are these. AMRep is the embedding to use when many samples are compared
with one another, the landmarks can be built from data that represent the samples to come, and the certificate of
fresh samples is small at an affordable number of landmarks: whenever its mean was at most $0.15$, with cover or
$k$-means landmarks, the squared distance was within $5\%$ of the squared MMD and closer to it than random Fourier
features of the same length.
Where the certificate stays above $0.3$, as it did for data that are high-dimensional at the scale of the kernel,
random features are closer to MMD. Neither the number of coordinates nor the size of a cover predicts which case
applies. Landmarks placed by $k$-means reach a given accuracy with fewer landmarks than the cover of the original
paper; the cover keeps a bound that holds before any sample is seen, which is sharp but too weak at affordable
radii to stand in for the certificate. Network traffic serves as the example of an application.

\bigskip
\noindent\textbf{How this report was prepared.}
The report was prepared by the author with the help of Claude, an AI system developed by Anthropic. Working under
the author's direction, the AI system carried out the literature survey, worked out the proofs, wrote the code, ran
the experiments and drafted the text. The numbers in the text were checked against the stored outputs of the
experiments. The statements about cited work were checked against the full texts of the sources where these are
openly available, in part through automated reading; for~\cite{rieger2010sampling,liu2011defense,wang2010llc} only
the abstracts were available, and the statements made about them do not go beyond the abstracts. A reader who
relies on a constant quoted from another paper should consult that paper.

\medskip
\noindent\textbf{Data and code.}
Chapters~\ref{ch:validation} and~\ref{ch:dimension} rest on synthetic Gaussian mixtures and one public data set,
Chapter~\ref{ch:comparison} on thirteen public data sets. No network traffic was used. The scripts that produce
every table and figure, their stored results and an implementation of AMRep for general use, the Python package
\texttt{amrep}, are available at \url{https://github.com/honzak88/amrep}.
\end{abstract}

\tableofcontents

\chapter{Introduction}\label{ch:intro}

This report is a follow-up study to the paper \emph{Network traffic fingerprinting based on approximated kernel
two-sample test}~\cite{kohout2018amrep}. That paper introduced an approximation of the maximum mean discrepancy
and was concerned with one application, the fingerprinting of network traffic: its derivation is phrased in terms
of network communication, and all its experiments use network traffic. The present study generalises it. It treats
the approximation as a general-purpose way of comparing samples, studies its theoretical properties, which the
original paper did not examine, and tests its use on data from other domains.

The maximum mean discrepancy (MMD)~\cite{gretton2012kernel} is a distance between probability distributions that is
estimated directly from samples, without estimating densities. Its exact estimate takes time quadratic in the sample
sizes and needs every observation of both samples. That is acceptable for a single two-sample test. It is an obstacle
for tasks that compare many samples with one another, such as nearest-neighbour search, clustering and classification
in which each object is itself a sample.

This report studies an approximation built for that setting. A set of landmark points is fixed in advance. Each
sample is mapped to a vector with one coordinate per landmark: its kernel mean embedding is projected onto the span of
the kernel functions at the landmarks and written in an orthonormal basis of that span. The Euclidean distance between
two such vectors approximates the MMD between the two samples. The vectors are updated online as observations arrive,
they can be stored, indexed and merged, and two of them are compared in time independent of the sample sizes. In the
vocabulary of kernel methods, this is a Nystr\"om approximation of the kernel mean
embedding~\cite{chatalic2022nystrom} with landmarks that are fixed and shared by all samples.

\section{Origin: fingerprints of network traffic}\label{sec:origin}

The approximation was introduced by Kohout and Pevn\'y~\cite{kohout2018amrep} for the analysis of network traffic,
under the name AMRep, the approximated MMD representation. In that work a \emph{message} is a basic unit of
communication, such as a packet, a flow or a request--response pair, described by a few numerical features, for
example its size, its duration and the time since the previous message. A \emph{message set} collects the messages that
share an identifier, for example the packets of one flow or all communication with one server. Each message set is
viewed as a sample from a probability distribution that characterises its source. The \emph{fingerprint} of a message
set is the fixed-length vector described above, and the distance between two fingerprints stands in for the MMD between
the two message sets. The landmarks are chosen as an $\varepsilon$-cover of a training set of messages, built by a
greedy algorithm (Algorithm~1 of~\cite{kohout2018amrep}). The fingerprints are then used with a $k$-nearest-neighbour
classifier to identify the application that produced a message set, and to cluster flows and web servers.

The paper derives the construction and evaluates it on network traffic. It leaves four questions open:
\begin{enumerate}
\item How far is the approximate distance from the MMD it approximates?
\item Which properties of MMD does the approximation keep, in particular the metric property that a characteristic
kernel gives?
\item What do the assumption of i.i.d.\ observations and the biased estimate of MMD contribute?
\item How does the construction compare with other fast estimators and approximations of MMD?
\end{enumerate}
This report answers them.

\section{Scope and terminology}\label{sec:scope}

None of the four questions is about network traffic, and nothing in the construction refers to it. The paper itself
notes that the representation can be used wherever a sample consists of a set of
observations~\cite{kohout2018amrep}. From here on the text therefore treats AMRep as a general-purpose approximation of MMD and uses the
vocabulary of the two-sample problem: observations are points of $\R^d$, a sample is a finite set of observations, and
samples are compared through the distributions they were drawn from. Table~\ref{tab:terms} relates this vocabulary to
that of~\cite{kohout2018amrep}. The name AMRep is kept for the method.

The name covers the embedding for any set of landmarks that is shared by all samples. \cite{kohout2018amrep} leaves
the construction of the landmark set to the purpose of its use: it names landmarks that follow the density of the
data as one option and follows the other, a cover, with rare events in mind. The results of
Chapter~\ref{ch:guarantees} hold for every landmark set unless a cover is assumed explicitly, and
Chapter~\ref{ch:comparison} compares three constructions: the cover, the centres of a $k$-means clustering and a
uniform sample of the training points. Where an experiment speaks of AMRep without naming the landmarks, they are a
cover.

\begin{table}[H]
\centering\small
\begin{tabularx}{\textwidth}{@{}>{\raggedright\arraybackslash}p{3.9cm} >{\raggedright\arraybackslash}p{3.5cm} Y@{}}
\toprule
Term in~\cite{kohout2018amrep} & Term in this report & Meaning\\
\midrule
message $m$ & observation, point $x$ & a point of $\R^d$\\
message set $R$ & sample $X$ & a finite set $\{x_1,\dots,x_n\}$ of observations\\
number of messages in a set & sample size $n$ & the number of observations in a sample\\
source of a message set (application, server) & distribution $P$; class & the distribution that the observations of a
sample follow; a label shared by samples with similar distributions\\
fingerprint & AMRep embedding $s(X)$ & the fixed-length vector that represents a sample; \cite{kohout2018amrep} stores
it before the whitening step of Section~\ref{sec:setting}\\
the set $\cL$, a cover of the training messages & landmarks $\cL$ & the points whose kernel functions span the subspace onto
which mean embeddings are projected\\
training set of messages $M$ & training points & the data from which the landmarks are chosen\\
\bottomrule
\end{tabularx}
\caption{Vocabulary of~\cite{kohout2018amrep} and of this report.}\label{tab:terms}
\end{table}

Network traffic remains the example of an application. Where a result has a direct practical reading there, the text
says so, and Section~\ref{sec:usecase} collects what the results imply for that application. The same setting, many
samples that have to be compared with one another, appears wherever the objects of interest are distributions observed
through samples, for example sets of local image descriptors~\cite{bo2009emk} and learning on
distributions~\cite{sutherland2016linear}.

\section{Contributions}

\begin{enumerate}[leftmargin=*]
\item \textbf{The AMRep distance is the MMD of projected mean embeddings and never exceeds MMD.} The squared error is
exactly the squared norm of the part of $\mu_1-\mu_2$ outside the landmark span (Theorem~\ref{thm:exact}).
\item \textbf{The error has a computable certificate.} One extra scalar $\rho$ per sample, updated online together
with the embedding, gives $\dL^2\le\MMD^2\le\dL^2+(\rho_1+\rho_2)^2$ for every pair of samples, with no assumption on
the data (Theorem~\ref{thm:cert}).
\item \textbf{The error is controlled by the distance of the observations to the landmarks, measured in kernel
widths.} For an $\varepsilon$-cover, $\MMD^2-\dL^2\le 4(1-e^{-2\gamma\varepsilon^2})$. The bound holds before any sample is
seen and is sharp in the worst case, which makes it weak at the radii that are affordable; it ties the choice of
landmarks to their quantisation error (Theorem~\ref{thm:apriori}, Proposition~\ref{prop:sharp}).
\item \textbf{Accuracy and conditioning of the kernel matrix are in provable tension}
(Theorem~\ref{thm:tradeoff}), and sampling noise makes accuracy beyond $\rho\approx n^{-1/2}$ useless
(Theorem~\ref{thm:sampling}). Together they set the target for the certificate: about $n^{-1/2}$, and no finer.
\item \textbf{The AMRep distance is a pseudo-metric with quantified identifiability:} two distributions with the
same embedding are within $2\sqrt{1-e^{-2\gamma\varepsilon^2}}$ in MMD (Proposition~\ref{prop:pseudo}).
\item \textbf{The i.i.d.\ assumption is not needed for the embedding to be meaningful.} The embedding of a sample is
an unbiased estimate of the embedding of the position-averaged distribution of its observations under any dependence;
independence gives the $n^{-1/2}$ rate and dependence replaces $n$ by an effective sample size
(Theorem~\ref{thm:sampling}).
\item \textbf{The bias of the plain MMD estimate equals the sampling variance of the embedding.} An unbiased
variant exists and stays index-compatible, but it ranks neighbours worse in the synthetic checks; the plain estimate
is the better choice for $k$-NN (Proposition~\ref{prop:size}, Table~\ref{tab:lam}).
\item \textbf{Position among MMD estimators.} The embedding coincides with the set-level feature of the
efficient match kernel~\cite{bo2009emk} and the estimator with the Nystr\"om mean
embedding~\cite{chatalic2022nystrom}. New are the deterministic, one-sided error statement, which holds for every
set of shared landmarks and therefore for those methods as well, and the bound for a cover
(Chapter~\ref{ch:prior}).
\item \textbf{What a cover costs, and what truncation saves.} The size of a cover is governed by the intrinsic
dimension of the data and by their extent in kernel widths, not by the number of coordinates, and it never exceeds
the number of training points. It measures the cost of the a priori bound, not the accuracy of the embedding.
Truncation to nearby landmarks keeps the storage per sample independent of the landmark count where the data spread
over many kernel widths (Chapter~\ref{ch:dimension}).
\item \textbf{A criterion for the use of AMRep, tested on thirteen real data sets.} The mean certificate of fresh
samples decides whether AMRep approximates MMD well; the number of coordinates and the size of a cover do not.
Where it was at most $0.15$, a threshold fixed before the comparison, the squared distance was within $5\%$ of the
squared MMD and closer to it than random Fourier features of the same length in every case; where it exceeded
$0.3$, random features were closer in $190$ of $197$ cases. Landmarks placed by $k$-means needed fewer landmarks than
a cover: with $64$ landmarks they were the more accurate ones on every data set
(Chapters~\ref{ch:comparison} and~\ref{ch:conclusions}).
\end{enumerate}

\section{The conclusions in brief}\label{sec:brief}

\noindent\textbf{Use AMRep} when many samples have to be compared with one another, the landmarks can be built from
data that represent the samples to come, and the mean certificate $\rho$ of fresh samples is at most $0.15$ at a
number of landmarks that is affordable. In every such case on thirteen real data sets, $263$ in all with cover or $k$-means
landmarks, the squared distance was within $5\%$ of the squared MMD and closer to it than random Fourier features of the same length, by
a factor of about $170$ in the median. The distance is then also a lower bound on MMD, and every sample carries a
certificate that bounds the error of each comparison it enters.

\medskip\noindent\textbf{Do not use it} for a single pair of samples or a calibrated test; when the certificate
stays above $0.3$, where random features were closer to MMD in $190$ of $197$ cases; or when no training data
represent the samples to come, because the error then grows and only the certificate shows it.

\medskip\noindent\textbf{What decides.} Neither the number of coordinates nor the size of a cover tells which case
applies. The certificate does, and it costs one number per sample. Landmarks placed by $k$-means reach a given accuracy with
fewer landmarks than the cover of~\cite{kohout2018amrep}: with $64$ landmarks they were more accurate on every
real data set, and with thousands the two were equivalent except where the cover failed. With $k$-means landmarks
and at most $4{,}096$ of them, AMRep was closer to MMD than random features on eleven of the thirteen data sets. Chapter~\ref{ch:conclusions} gives the
conclusions in full, with the evidence for each.

\section{Organisation}

Chapter~\ref{ch:guarantees} states and proves the guarantees. Chapter~\ref{ch:prior} places AMRep among the other
estimators of MMD by cost, error statement and parameters. Chapter~\ref{ch:validation} checks every statement
numerically on synthetic data and compares AMRep with random Fourier features at equal vector length. The scripts
that produce the tables, and an implementation of AMRep for general use, the Python package \texttt{amrep}, are
available at \url{https://github.com/honzak88/amrep}. Chapter~\ref{ch:dimension} examines what a
cover costs as the dimension of the data grows, what a fixed number of landmarks then loses, and what truncation to
nearby landmarks saves. Chapter~\ref{ch:comparison} compares AMRep with other embeddings of samples on thirteen
real data sets and tests two criteria for its use. Chapter~\ref{ch:conclusions} states when AMRep is the right
choice, when it is not, and how to set it up. Chapter~\ref{ch:outlook} returns to the traffic application and lists
the open problems and the work that remains.

\chapter{Approximation guarantees}\label{ch:guarantees}

AMRep replaces the MMD between two samples by a Euclidean distance between fixed-length vectors. This chapter says
how far the two are apart (Section~\ref{sec:error}) and which properties of MMD survive the replacement
(Section~\ref{sec:carry}). All results are proved here; their numerical checks are in Chapter~\ref{ch:validation}.

\section{Setting and notation}\label{sec:setting}

Throughout, $k(x,y)=\exp(-\gamma\norm{x-y}^2)$ on $\R^d$ with $\gamma>0$, $\cH$ is its RKHS and $k_x:=k(x,\cdot)$, so
$\norm{k_x}=1$ and $\ip{f}{k_x}=f(x)$. Remark~\ref{rem:kernels} says which statements hold for other kernels. For a
probability measure $P$ on $\R^d$, $\mu_P:=\int k_x\,dP(x)\in\cH$ is its mean embedding and
$\MMD(P,Q)=\norm{\mu_P-\mu_Q}$. A sample $X=\{x_1,\dots,x_n\}$ of points of $\R^d$, its observations, is identified
with its empirical measure, so $\mu_X=\frac1n\sum_i k_{x_i}$, and for two samples $\MMD(X,Y)$ is the biased estimate of
MMD~\cite{gretton2012kernel}, equation~(1) of~\cite{kohout2018amrep}. It is called the \emph{plain estimate} below.
Where two samples $X$ and $Y$ appear together, $n_1$ and $n_2$ are their sizes.

Let $\cL=\{l_1,\dots,l_m\}\subset\R^d$ be distinct landmarks, $K=(k(l_i,l_j))_{ij}$ (positive definite, because the
Gaussian kernel is strictly positive definite), $\kL(x):=(k(l_1,x),\dots,k(l_m,x))^\top$,
$\cH_\cL:=\operatorname{span}\{k_{l_1},\dots,k_{l_m}\}$ and $\Pi$ the orthogonal projector onto $\cH_\cL$.
Fix $W\in\R^{m\times m}$ with $W^\top W=K^{-1}$ and put
\[
z(x):=W\kL(x),\qquad \varphi(P):=\int \kL(x)\,dP(x),\qquad s(P):=\int z(x)\,dP(x)=W\varphi(P).
\]
$\varphi(P)$ is the vector $\varphi(\mu)$ of~\cite{kohout2018amrep}, $s(P)$ is the \emph{AMRep embedding} of $P$, and
$\dL(P,Q):=\norm{s(P)-s(Q)}_2$ is the \emph{AMRep distance}; for a sample, $s(X)=\frac1n\sum_i z(x_i)$. The step from
$\varphi$ to $s$ is called whitening. Two further quantities are used:
\[
\pL(x):=\norm{k_x-\Pi k_x},\qquad \rhoL(P):=\Bigl(\int \pL(x)^2\,dP(x)\Bigr)^{1/2},
\]
the \emph{power function} of $\cL$ and its root mean square under $P$. Finally $\eta(t):=\sqrt{1-e^{-2t}}$.

\begin{lemma}[projection form]\label{lem:proj}
For probability measures $P,Q$: $\Pi\mu_P=\sum_i\alpha_i k_{l_i}$ with $\alpha=K^{-1}\varphi(P)$, and
$\ip{s(P)}{s(Q)}=\ip{\Pi\mu_P}{\Pi\mu_Q}$. Hence $\dL(P,Q)=\norm{\Pi(\mu_P-\mu_Q)}$,
$\norm{z(x)}=\norm{\Pi k_x}$ and $\pL(x)^2=1-\norm{z(x)}^2$.
\end{lemma}
\begin{proof}
The normal equations of $\min_\alpha\norm{\sum_i\alpha_ik_{l_i}-\mu_P}^2$ are $K\alpha=(\ip{\mu_P}{k_{l_i}})_i=\varphi(P)$,
by the reproducing property. Then $\ip{\Pi\mu_P}{\Pi\mu_Q}=\varphi(P)^\top K^{-1}\varphi(Q)=\ip{W\varphi(P)}{W\varphi(Q)}$.
The last two claims are the case $P=Q=\delta_x$ and Pythagoras.
\end{proof}

\begin{remark}[Cholesky convention]\label{rem:chol}
With $K=CC^\top$, $C$ lower triangular, $W=C^{-1}$. With $K=R^\top R$, $R$ upper triangular (MATLAB \texttt{chol}),
$W=R^{-\top}$. Equation~(9) of~\cite{kohout2018amrep} and the steps after it follow the second convention, while the
text there states the first; the final form $(\varphi_1-\varphi_2)^\top K^{-1}(\varphi_1-\varphi_2)$ is the same.
\end{remark}

\section{Error of the approximation}\label{sec:error}

\begin{theorem}[exact decomposition]\label{thm:exact}
For all probability measures $P,Q$ on $\R^d$, in particular for all pairs of samples,
\[
\MMD^2(P,Q)=\dL^2(P,Q)+\norm{(I-\Pi)(\mu_P-\mu_Q)}^2 .
\]
Hence $\dL\le\MMD$, and $\cL\subset\cL'$ implies $\dL\le d_{\cL'}\le\MMD$.
\end{theorem}
\begin{proof}
Pythagoras for the orthogonal projector $\Pi$ and Lemma~\ref{lem:proj}; for nested landmark sets the subspaces are
nested.
\end{proof}

\begin{theorem}[computable certificate]\label{thm:cert}
Let $A$ be a self-adjoint operator on $\cH$ with $0\preceq A\preceq I$, and define
$d_A(P,Q)^2:=\ip{\mu_P-\mu_Q}{A(\mu_P-\mu_Q)}$ and $\rho_A(P)^2:=\int\ip{k_x}{(I-A)k_x}\,dP(x)$. Then
\begin{enumerate}[label=(\roman*)]
\item $0\le\MMD^2(P,Q)-d_A^2(P,Q)\le\bigl(\rho_A(P)+\rho_A(Q)\bigr)^2$;
\item $0\le\MMD(P,Q)-d_A(P,Q)\le\rho_A(P)+\rho_A(Q)$;
\item if $d_A(P,Q)>0$, then $\MMD/d_A-1\le\bigl(\rho_A(P)+\rho_A(Q)\bigr)^2/(2d_A^2)$.
\end{enumerate}
For $A=\Pi$ this reads $\dL^2\le\MMD^2\le\dL^2+(\rhoL(P)+\rhoL(Q))^2$, and for a sample
\[
\rhoL(X)^2=1-\frac1n\sum_{i=1}^n\norm{z(x_i)}^2 .
\]
\end{theorem}
\begin{proof}
Let $B:=(I-A)^{1/2}$. Then $\MMD^2-d_A^2=\norm{B(\mu_P-\mu_Q)}^2\le(\norm{B\mu_P}+\norm{B\mu_Q})^2$, and
$\norm{B\mu_P}\le\int\norm{Bk_x}\,dP\le(\int\norm{Bk_x}^2dP)^{1/2}=\rho_A(P)$ by the triangle inequality for Bochner
integrals and Jensen. For (ii), $(\MMD-d_A)^2\le(\MMD-d_A)(\MMD+d_A)$. For (iii),
$\MMD-d_A=(\MMD^2-d_A^2)/(\MMD+d_A)\le(\rho_A(P)+\rho_A(Q))^2/(2d_A)$. The case $A=\Pi$ uses Lemma~\ref{lem:proj}.
\end{proof}

\begin{remark}\label{rem:cert}
(a) The certificate makes no assumption on the data: it holds for every pair of samples and every pair of
distributions, covered by the landmarks or not.
(b) $q_X:=\frac1n\sum_i\norm{z(x_i)}^2$ is a running mean, so $\rhoL(X)=\sqrt{1-q_X}$ is stored and updated with the
embedding at the cost of one quadratic form $\kL(x)^\top K^{-1}\kL(x)$ per observation; where $\kL(x)$ is sparse only
the corresponding block of $K^{-1}$ is touched.
(c) The theorem covers regularised embeddings: $A_\tau$ with $\ip{k_x}{A_\tau k_y}=\kL(x)^\top(K+\tau I)^{-1}\kL(y)$
satisfies $0\preceq A_\tau\preceq\Pi$, and so do truncated eigendecompositions of $K$.
(d) $\rhoL(X)\to1$ when the points of $X$ are far from all landmarks, so $\rhoL$ also flags samples that lie
outside the region the landmark set represents.
\end{remark}

\begin{theorem}[a priori bound]\label{thm:apriori}
For every $x\in\R^d$,
\[
\pL(x)^2\le 1-\exp\bigl(-2\gamma\dist(x,\cL)^2\bigr)\le 2\gamma\dist(x,\cL)^2 .
\]
Consequently $\rhoL(P)^2\le2\gamma D_\cL(P)$ with the quantisation error $D_\cL(P):=\int\dist(x,\cL)^2dP(x)$, and if $P$
is supported within distance $\varepsilon$ of $\cL$, then $\rhoL(P)\le\eta(\gamma\varepsilon^2)\le\sqrt{2\gamma}\,\varepsilon$.
\end{theorem}
\begin{proof}
$\Pi k_x$ is the best approximation of $k_x$ in $\cH_\cL$, so it is at least as good as the best multiple of $k_l$ for
the landmark $l$ nearest to $x$: $\pL(x)^2\le\min_c\norm{k_x-ck_l}^2=1-k(x,l)^2=1-e^{-2\gamma\norm{x-l}^2}$. The second
inequality is $1-e^{-u}\le u$; the rest follows by integration.
\end{proof}

\begin{corollary}[$\varepsilon$-covers]\label{cor:cover}
If all points of the samples $X$ and $Y$ lie within $\varepsilon$ of $\cL$, which the greedy cover (Algorithm~1
of~\cite{kohout2018amrep}) guarantees for every point it was run on, then
\[
0\le\MMD^2(X,Y)-\dL^2(X,Y)\le4\,\eta(\gamma\varepsilon^2)^2\le8\gamma\varepsilon^2,\qquad
0\le\MMD-\dL\le2\,\eta(\gamma\varepsilon^2).
\]
The same holds for distributions supported within $\varepsilon$ of $\cL$.
\end{corollary}

\noindent The corollary is a worst-case statement, and at radii that are affordable it is a weak one. It bounds the
certificate of a covered sample by $\eta(\gamma\varepsilon^2)$, which is $0.63$ at $\gamma\varepsilon^2=1/4$ and $0.34$
at $1/16$; a guaranteed $\rhoL\le0.15$ needs $\gamma\varepsilon^2\le0.011$. Proposition~\ref{prop:sharp} shows that the
bound cannot be improved. What a cover guarantees is therefore that no covered observation is lost to the embedding:
each keeps at least the share $e^{-2\gamma\varepsilon^2}$ of its squared norm under the projection, $61\%$ at
$\gamma\varepsilon^2=1/4$. It does not guarantee an accurate approximation of MMD. How accurate the approximation is for
given samples is told by the certificate of Theorem~\ref{thm:cert}, which is usually far below the bound
(Remark~\ref{rem:rates}).

\begin{remark}[which landmarks]\label{rem:landmarks}
The two constructions named in~\cite{kohout2018amrep} control $\rhoL$ in two ways. An $\varepsilon$-cover bounds
$\sup\dist(x,\cL)$ and gives a uniform guarantee for every covered sample, including rare ones. Landmarks that
follow the density (self-organising maps in~\cite{kohout2018amrep}; $k$-means is another choice) minimise the average distortion $D_\cL$ of the pooled training
data, which lowers the average $\rhoL$ for a given $m$ but guarantees nothing for samples in sparse regions.
\cite{kohout2018amrep} leaves the choice to the purpose and follows the cover, with rare events in mind.
Theorems~\ref{thm:exact} and~\ref{thm:cert} hold for either choice. Section~\ref{sec:cmp-landmarks} compares the two on
real data.
\end{remark}

\begin{proposition}[sharpness]\label{prop:sharp}
(i) Let $\cL=\{l\}$, $\norm{x-l}=\varepsilon$, $P=\delta_x$, $Q=\delta_l$. Then
$\MMD^2-\dL^2=\eta(\gamma\varepsilon^2)^2=(\rhoL(P)+\rhoL(Q))^2$, so Theorem~\ref{thm:cert}(i) holds with equality.
(ii) Let $\cL=\{l\}$, $x_\pm=l\pm\varepsilon u$ with $\norm u=1$, $P=\delta_{x_+}$, $Q=\delta_{x_-}$. Then $\dL(P,Q)=0$
while $\MMD^2(P,Q)=2-2e^{-4\gamma\varepsilon^2}$, and
\[
\frac{\MMD^2-\dL^2}{4\,\eta(\gamma\varepsilon^2)^2}=\frac{1+e^{-2\gamma\varepsilon^2}}{2}\longrightarrow1
\quad(\gamma\varepsilon^2\to0).
\]
Corollary~\ref{cor:cover} therefore cannot be improved in general, not even in the constant, without assumptions on
how the landmarks surround the data.
\end{proposition}
\begin{proof}
(i) With $a=e^{-\gamma\varepsilon^2}$: $\MMD^2=2-2a$, $\dL^2=(a-1)^2$, difference $1-a^2$; $\rhoL(P)^2=\pL(x)^2=1-a^2$ and
$\rhoL(Q)=0$. (ii) $k(x_+,l)=k(x_-,l)$, so the embeddings coincide; $\MMD^2=2-2k(x_+,x_-)$ and
$1-e^{-4t}=(1-e^{-2t})(1+e^{-2t})$.
\end{proof}

\begin{proposition}[expected error under sampling]\label{prop:expgap}
Let the observations of $X$ be independent draws from $P$ and those of $Y$ independent draws from $Q$. Then
\begin{multline*}
\E\bigl[\MMD^2(X,Y)-\dL^2(X,Y)\bigr]\\
=\norm{(I-\Pi)(\mu_P-\mu_Q)}^2+\frac{\rhoL(P)^2-\norm{(I-\Pi)\mu_P}^2}{n_1}+\frac{\rhoL(Q)^2-\norm{(I-\Pi)\mu_Q}^2}{n_2}.
\end{multline*}
\end{proposition}
\begin{proof}
Put $r(x):=(I-\Pi)k_x$. The error is $\norm{\frac1{n_1}\sum_ir(x_i)-\frac1{n_2}\sum_jr(y_j)}^2$, a squared
difference of two independent sample means with $\E\norm{r(x)}^2=\rhoL^2$ and $\E r(x)=(I-\Pi)\mu$.
\end{proof}

\begin{remark}[why the certificate is conservative; rates in dense regions]\label{rem:rates}
The error has a population part, which the certificate bounds by $(\rhoL(P)+\rhoL(Q))^2$, and a sampling part of at most
$\rhoL^2/n$ per sample. The population part is usually far below its bound because residuals of different
observations are not aligned; in Section~\ref{sec:val-bounds} the observed error never exceeded $41\%$ of the
certificate, and the ratio of median error to median certificate was between $0.4\%$ and $9\%$. Where landmarks fill the
region that contains the data, sampling inequalities give error estimates for infinitely smooth kernels, the
Gaussian among them, with exponential convergence orders in the fill distance~\cite{rieger2010sampling}; Table~\ref{tab:gap} is consistent
with this: each halving of $\gamma\varepsilon^2$ below $0.5$ lowers the median relative error by a factor of at least
$4$ and often by one to two orders of magnitude. Neither effect is guaranteed. Where the observations are not
surrounded by landmarks, as in data that are high-dimensional at the scale of the kernel, the certificate comes
close to the a priori bound: at $\gamma\varepsilon^2=1/4$, where the bound is $0.63$, the mean certificate of fresh
samples ranged from $0.04$ to $0.53$ over eleven real data sets (Table~\ref{tab:rule}).
\end{remark}

\begin{theorem}[accuracy against conditioning]\label{thm:tradeoff}
For every landmark $l_j$,
\[
\lambda_{\min}(K)\le p_{\cL\setminus\{l_j\}}(l_j)^2=\frac1{(K^{-1})_{jj}},
\qquad\text{hence}\qquad \operatorname{cond}_2(K)\ge\max_j\,(K^{-1})_{jj}.
\]
\end{theorem}
\begin{proof}
By the Schur complement, $(K^{-1})_{jj}=\bigl(1-k_j^\top K_{-j}^{-1}k_j\bigr)^{-1}$, where $K_{-j}$ is $K$ without row
and column $j$ and $k_j$ is column $j$ without its diagonal entry; the bracket is $p_{\cL\setminus\{l_j\}}(l_j)^2$ by
Lemma~\ref{lem:proj}. Also $(K^{-1})_{jj}\le\lambda_{\max}(K^{-1})=1/\lambda_{\min}(K)$, and
$\lambda_{\max}(K)\ge\operatorname{tr}(K)/m=1$.
\end{proof}

\begin{remark}\label{rem:uncertainty}
A landmark set dense enough that one landmark is reproduced by the others with error $\eta$ has condition number at
least $\eta^{-2}$: good approximation of points near the landmarks and a well-conditioned $K$ exclude each other.
This is the uncertainty relation known for radial basis function interpolation~\cite{schaback1995error}.
\end{remark}

\section{What carries over from MMD}\label{sec:carry}

\begin{proposition}[pseudo-metric and identifiability]\label{prop:pseudo}
(i) $\dL$ is a pseudo-metric on probability measures, and $\dL(P,Q)=0$ if and only if
$\int k(l_i,x)\,dP(x)=\int k(l_i,x)\,dQ(x)$ for $i=1,\dots,m$, that is, if and only if the Gaussian-smoothed
densities $P*N(0,\tfrac1{2\gamma}I)$ and $Q*N(0,\tfrac1{2\gamma}I)$ agree at every landmark.
(ii) If $P$ and $Q$ are supported within $\varepsilon$ of $\cL$, then
$\dL(P,Q)\le\MMD(P,Q)\le\dL(P,Q)+2\,\eta(\gamma\varepsilon^2)$. In particular, distributions with equal embeddings
satisfy $\MMD(P,Q)\le2\,\eta(\gamma\varepsilon^2)$.
(iii) By Proposition~\ref{prop:sharp}(ii), the bound in (ii) is attained to first order.
\end{proposition}
\begin{proof}
(i) $\dL$ is the Euclidean norm of a linear image of $\mu_P-\mu_Q$; it vanishes iff
$\ip{\mu_P-\mu_Q}{k_{l_i}}=0$ for all $i$, and $k(l,x)=(\pi/\gamma)^{d/2}$ times the $N(x,\frac1{2\gamma}I)$ density at
$l$. (ii) Theorem~\ref{thm:cert}(ii) and Theorem~\ref{thm:apriori}.
\end{proof}

\noindent The characteristic property of the Gaussian kernel is thus kept in quantitative form: what the embedding
cannot tell apart is close in MMD, and the tolerance vanishes as $\gamma\varepsilon^2\to0$.

\begin{theorem}[sampling, without identical distribution]\label{thm:sampling}
Let $X=(x_1,\dots,x_n)$ be random observations with an arbitrary joint distribution and let
$\bar P_X:=\frac1n\sum_t\operatorname{Law}(x_t)$ be the average of their marginal distributions.
\begin{enumerate}[label=(\alph*)]
\item $\E\,s(X)=s(\bar P_X)$.
\item $\E\norm{s(X)-s(\bar P_X)}^2=\frac1{n^2}\sum_{t,u}c_{tu}$ with
$c_{tu}:=\E\ip{z(x_t)-\E z(x_t)}{z(x_u)-\E z(x_u)}$, and $c_{tt}\le1$.
\item If the observations are independent, then $\E\norm{s(X)-s(\bar P_X)}^2\le1/n$ and, with probability at least
$1-\delta$, $\norm{s(X)-s(\bar P_X)}\le n^{-1/2}\bigl(1+\sqrt{2\log(1/\delta)}\bigr)$.
\item If the samples $X$ and $Y$ are independent of each other and each has independent observations, then with
probability at least $1-\delta$
\[
\bigl|\dL(X,Y)-\MMD(\bar P_X,\bar P_Y)\bigr|\le\rhoL(\bar P_X)+\rhoL(\bar P_Y)
+\bigl(n_1^{-1/2}+n_2^{-1/2}\bigr)\bigl(1+\sqrt{2\log(2/\delta)}\bigr).
\]
\end{enumerate}
\end{theorem}
\begin{proof}
(a) Linearity of $s$. (b) Expand the square; $c_{tt}\le\E\norm{z(x_t)}^2\le1$. (c) Independence removes the terms
$t\ne u$. The map $(x_1,\dots,x_n)\mapsto\norm{s(X)-s(\bar P_X)}$ changes by at most $2/n$ when one observation
changes, so McDiarmid's inequality gives a deviation of at most $\sqrt{2\log(1/\delta)/n}$ above the mean, which is at
most $n^{-1/2}$ by Jensen. (d) $|\dL(X,Y)-\dL(\bar P_X,\bar P_Y)|\le\norm{s(X)-s(\bar P_X)}+\norm{s(Y)-s(\bar P_Y)}$,
then (c) with $\delta/2$ for each sample and Theorem~\ref{thm:cert}(ii) for the populations.
\end{proof}

\begin{remark}[what replaces the i.i.d.\ assumption]\label{rem:iid}
The embedding of a sample estimates the embedding of $\bar P_X$, the distribution of an observation drawn at a random
position of the sample, without bias and under any dependence. Independence is needed only for the rate; with
dependent observations (b) reads $\E\norm{s(X)-s(\bar P_X)}^2=v/n_{\mathrm{eff}}$ with $v:=\frac1n\sum_tc_{tt}$ and
$n_{\mathrm{eff}}:=n\sum_tc_{tt}/\sum_{t,u}c_{tu}$, which equals $n$ for independent observations and is smaller under
positive correlation (Table~\ref{tab:dep}). Order is not represented, because $\bar P_X$ is invariant under
permutations; it can be brought in by redefining an observation, for example as a pair of consecutive elements of a
sequence (in the traffic application, two consecutive packets), which changes none of the results here.
\end{remark}

\begin{remark}[matching approximation to sampling]\label{rem:match}
By (d), an approximation error $\rhoL$ below $n^{-1/2}$ is hidden by sampling error. For samples of at most a
few hundred observations $n^{-1/2}\ge0.05$, so by Theorem~\ref{thm:tradeoff} there is no reason to refine the landmark
set into the ill-conditioned regime.
\end{remark}

\begin{proposition}[the sample-size term]\label{prop:size}
Let the observations of $X$ be i.i.d.\ from $P$, those of $Y$ i.i.d.\ from $Q$, and the two samples independent. Put
$v_\cL(P):=\E_P\norm{z(x)-s(P)}^2\in[0,1]$.
\begin{enumerate}[label=(\roman*)]
\item $\E\,\dL^2(X,Y)=\dL^2(P,Q)+v_\cL(P)/n_1+v_\cL(Q)/n_2$, and $v_\cL(P)/n_1=\E\norm{s(X)-s(P)}^2$.
\item With $q_X:=\frac1n\sum_i\norm{z(x_i)}^2$ and $c_X:=(q_X-\norm{s(X)}^2)/(n-1)$ for a sample of size $n$ one has
$\E\,c_X=v_\cL(P)/n$, so $\norm{s(X)-s(Y)}^2-c_X-c_Y$ is an unbiased estimate of $\dL^2(P,Q)$.
\item For a fixed query sample $X$, ranking candidate samples $X_j$ by the corrected value is Euclidean
nearest-neighbour search of $(s(X),0)$ among the lifted vectors $\bigl(s(X_j),\sqrt{c_{\max}-c_{X_j}}\bigr)$,
$c_{\max}:=\max_jc_{X_j}$.
\end{enumerate}
\end{proposition}
\begin{proof}
(i) Variance of two independent sample means. (ii) $\E q_X=\E\norm{z}^2$ and
$\E\norm{s(X)}^2=\norm{s(P)}^2+v_\cL(P)/n$, so $\E[q_X-\norm{s(X)}^2]=v_\cL(P)(1-1/n)$.
(iii) $\norm{(s,0)-(s_j,\sqrt{c_{\max}-c_j})}^2=\norm{s-s_j}^2-c_j+c_{\max}$.
\end{proof}

\begin{remark}[which estimate to rank with]\label{rem:rank}
The term $v_\cL/n$ that the plain estimate adds is the mean squared sampling error of the candidate's own embedding:
a candidate built from few observations is charged for its unreliability. Removing it leaves an estimate whose noise
is of the same order as the removed term, and a minimum over many candidates then selects negative fluctuations of
small candidates. In the synthetic checks the unbiased ranking is clearly worse and the plain distance is at or near
the optimum of a one-parameter family between the two (Table~\ref{tab:lam}). The corrected value remains the right
quantity when distances are thresholded or compared across pairs of unequal sizes, for example in similarity graphs
or two-sample decisions. This remark is an empirical finding with a heuristic explanation, not a theorem.
\end{remark}

\section{Other kernels}\label{sec:kernels}

\begin{remark}[beyond the Gaussian kernel]\label{rem:kernels}
The Gaussian form of $k$ enters at three places only: the explicit bound of Theorem~\ref{thm:apriori} with its
consequences, the examples of Proposition~\ref{prop:sharp}, and the reading of Proposition~\ref{prop:pseudo}(i)
through smoothed densities. Everything else uses two facts: $k$ is a positive definite kernel with $k(x,x)=1$, and $K$
is invertible. For any measurable kernel with these two properties, on any input space, Lemma~\ref{lem:proj},
Theorems~\ref{thm:exact}, \ref{thm:cert}, \ref{thm:tradeoff} and~\ref{thm:sampling} and
Propositions~\ref{prop:expgap} and~\ref{prop:size} hold as stated, and the proof of Theorem~\ref{thm:apriori} gives
\[
\pL(x)^2\le1-\max_{l\in\cL}k(x,l)^2 .
\]
For a radial kernel $k(x,y)=\psi(\norm{x-y})$ with $\psi$ non-increasing and non-negative on $[0,\varepsilon]$,
Corollary~\ref{cor:cover} and Proposition~\ref{prop:pseudo}(ii) therefore hold with $\eta(\gamma\varepsilon^2)^2$
replaced by $1-\psi(\varepsilon)^2$.
\end{remark}

\chapter{Position among MMD estimators}\label{ch:prior}

AMRep belongs to the estimators that turn each sample into a fixed-length vector whose Euclidean distance approximates
the empirical MMD, and within that family to the landmark projections. Its embedding formula is not new: it
coincides with the set-level feature of the efficient match kernel of 2009~\cite{bo2009emk}, and the estimator is a
Nystr\"om approximation of the mean embedding~\cite{chatalic2022nystrom}. What the landmark projections lacked is an
error statement that is deterministic, one-sided and computable per sample; Chapter~\ref{ch:guarantees} supplies it
for every set of shared landmarks. The cover of~\cite{kohout2018amrep} adds a bound that holds before any sample is
seen, at the price of a landmark count that grows exponentially with the intrinsic dimension of the data
(Chapter~\ref{ch:dimension}). The fast two-sample tests, which make up most of the literature, solve a different
problem, one pair of large samples, and mostly leave no reusable representation of a sample.

Notation in this chapter: $n$ points per sample ($n_1,n_2$ where two samples differ), $d$ their dimension, $N$ samples,
$D$ random features, $m$ or $\ell$ landmarks, $J$ test locations, $\kappa:=\sup_xk(x,x)$, and $t$ a tolerance.

\section{Families of estimators}\label{sec:families}

\subsection{Exact and subsampled statistics}

Exact estimation costs quadratic time per pair, and its error is purely statistical. Gretton et
al.~\cite{gretton2012kernel} compute the biased and the unbiased statistic in $O((n_1+n_2)^2)$ and bound the deviation
of the biased one from the population MMD by $2(\sqrt{\kappa/n_1}+\sqrt{\kappa/n_2})$ plus an exponentially small
tail, without any dimension term. The cheaper statistics stay unbiased and pay in variance. The linear-time statistic
of the same paper averages the kernel over disjoint pairs in $O(n)$ time and constant memory. Block statistics average
exact estimates over blocks~\cite{zaremba2013btest}, at $O(n^{3/2}d)$ for the usual block size as stated
in~\cite{zhao2015fastmmd}. Incomplete $U$-statistics sum over a chosen design of
pairs~\cite{schrab2022incomplete}. What they lose is quantified in~\cite{domingo2023ctt}: a block test with block
size $B$ separates two distributions only when their MMD exceeds order $(Bn)^{-1/4}$, and an incomplete test with
$\ell$ terms only above $\ell^{-1/4}$, so both need quadratic time to match the exact test. None of these methods
produces a representation of a sample; every comparison needs the raw points of both samples.

\subsection{Random-feature embeddings}

Random Fourier features give each sample a $D$-dimensional mean vector whose squared distance is, over the random
frequencies, an unbiased estimate of the empirical squared MMD, at $O(nDd)$ time~\cite{zhao2015fastmmd}. For a fixed
pair of samples, Sutherland and Schneider~\cite{sutherland2015error} bound the error of the squared MMD by a tail of
$2\exp(-Dt^2/128)$ and its mean by $8\sqrt{2\pi/D}$. The uniform bound of~\cite{zhao2015fastmmd} over all samples in a
compact set $M$ carries a factor $(\sigma_p\diam(M)/t)^2$ and the exponent $-Dt^2/(64(d+2))$, so the dimension enters
once the guarantee has to hold for all pairs. The error is two-sided, of order $D^{-1/2}$, and does not depend on
where the data lie. For testing, Choi and Kim~\cite{choi2024rff} show that a fixed number of features cannot give a
consistent test, that a number of features growing with the sample size attains the minimax separation rate, in
sub-quadratic time for sufficiently smooth alternatives, while quadratic time or more can be needed otherwise, and that $200$
features matched the power of the exact test in all but one of their simulation scenarios, where $1{,}000$ did. Embeddings of this kind serve many samples at
once: \cite{sutherland2016linear} computes random-feature vectors for $N$ samples in $O(NnD)$, where Gram-matrix
approaches need $O(N^2n^2)$, and uses the random-feature mean embedding as its MMD baseline. Deterministic quadrature
in the frequency domain is a low-dimensional alternative with lower error~\cite{dao2017quadrature}.

\subsection{Landmark projections}

Projection of the mean embedding onto the span of kernel functions at landmark points, the construction of AMRep,
appears three more times in the literature, each time with other landmarks and other guarantees.

Bo and Sminchisescu~\cite{bo2009emk} introduced it for sets of image descriptors. Their local feature map is
$G\,k_Z(x)$ with $G^\top G=K_{ZZ}^{-1}$ and their set-level feature is the average of these vectors, which is the AMRep
embedding $s(X)$ of Section~\ref{sec:setting}. The $D$ basis vectors are learned by minimising the mean
reconstruction error, the cost per set is $O(nDd+D^2)$, $D$ is $1{,}000$ in the main experiments, no error bound is
proved, and neither MMD nor the Nystr\"om method is mentioned. The quantity that this learning step minimises,
$-\frac1F\sum_ik_Z(x_i)^\top K_{ZZ}^{-1}k_Z(x_i)$, is for a kernel with $k(x,x)=1$ the $\rhoL^2$ of
Theorem~\ref{thm:cert} up to an additive constant. The efficient match kernel can therefore be read as the landmark
set that minimises the average certificate of the training data.

Chatalic et al.~\cite{chatalic2022nystrom} analyse the same projection with landmarks drawn uniformly from each
sample: about $\sqrt n\log\sqrt n$ landmarks keep the $n^{-1/2}$ rate under fast spectral decay, in probability, and
every distribution has its own landmark set, so vectors of different samples do not share coordinates. The same group
later projects both samples of one pair on landmarks drawn from the pooled sample by approximate leverage
scores~\cite{chatalic2025permutation}, at $O(n\ell^2)$ plus $O(\ell^3)$. Their bound is
\[
\bigl|\MMD(P,Q)-\widehat{\MMD}_\ell\bigr|\le10\,\kappa^{1/2}\sqrt{\log(8/\delta)}\,\bigl(n_1^{-1/2}+n_2^{-1/2}\bigr)
\]
once $\ell$ exceeds a threshold set by the effective dimension; it is two-sided and probabilistic, and the
experiments take $\ell=\sqrt n$.

AMRep~\cite{kohout2018amrep} differs in two respects: the landmarks are fixed before the samples arrive, and they
are shared by all samples. The paper leaves their construction to the purpose, names landmarks that follow the
density of the data as one option, and itself uses an $\varepsilon$-cover, so that rare samples are represented as
well.

\subsection{Evaluations at reference points}

Two further lines evaluate mean embeddings at a few points without approximating MMD by a projection. Reference-set
MMD compares the averaged kernel values of two samples at a small set of reference points, with weights and without
any inverse kernel matrix~\cite{cheng2019anisotropic,cloninger2018reference}. Its error bound is non-probabilistic
and expressed through diffusion from the reference points. In the notation of Section~\ref{sec:setting} it is the
vector $\varphi$ before the step $K^{-1}$. The ME and SCF
tests~\cite{chwialkowski2015fast,jitkrittum2016interpretable} use a few locations, at most ten in their experiments, normalise the differences
by their sample covariance instead of the kernel matrix, and optimise the locations for test power at
$O(J^3+J^2n+dJn)$. The result is a random metric with a $\chi^2$ null distribution. It is not an estimate of MMD, and
neither paper relates it to MMD by a bound.

\subsection{Sample compression}

Coresets keep the estimator and shrink the sample. Compress Then Test~\cite{domingo2023ctt} reduces each sample to
a coreset of its own points, of the order of $2^g\sqrt n$ of them for a fixed number of bins, in near-linear time and guarantees
\[
\bigl|\MMD(X,Y)-\MMD(\hat X,\hat Y)\bigr|\le\frac{R}{2^g\sqrt{n_1}}+\frac{R}{2^g\sqrt{n_2}}
\]
with high probability, where $R$ is polylogarithmic for compactly supported or subexponential data. Among
sub-quadratic methods this is the strongest fidelity. The representation, however, is a point set: comparing two
compressed samples costs the product of their sizes, there is no common vector space for an index or for $k$-means,
and the compression needs the whole sample.

\subsection{Kernel quadrature and interpolation}

The theory behind the guarantees of Chapter~\ref{ch:guarantees} is that of kernel quadrature and interpolation. The
coefficients $\alpha=K^{-1}\varphi(P)$ are the weights of the quadrature rule on the nodes $\cL$ with the smallest
worst-case error over the unit ball of $\cH$, and that error is $\norm{(I-\Pi)\mu_P}$. The link between such rules,
kernel interpolation and the power function is standard in the kernel quadrature
literature~\cite{karvonen2021integration}, where convergence in terms of the fill distance of the nodes is
studied~\cite{kanagawa2020convergence}. AMRep thus compares two distributions through their optimally weighted
quadrature rules on a common node set. The trade-off of Theorem~\ref{thm:tradeoff} is the uncertainty relation
of~\cite{schaback1995error}, with a self-contained proof, and the fast rates in dense regions mentioned in
Remark~\ref{rem:rates} come from sampling inequalities~\cite{rieger2010sampling}.

\section{Head-to-head comparison}\label{sec:headtohead}

\subsection{Cost and parameters}

Table~\ref{tab:cost} compares what each method stores and what it costs. The AMRep costs follow from its definition:
$nm$ kernel evaluations and one triangular solve per sample. The coreset cost per pair is the product of the two
coreset sizes. For $N$ samples the embedding methods need $O(N)$ embeddings and $O(N^2)$ vector distances, while the
statistics of the first two rows need $O(N^2)$ passes over raw points.

\begin{table}[H]
\centering\small
\begin{tabularx}{\textwidth}{@{}l Y l l Y@{}}
\toprule
Method & Stored per sample & Time per sample & Time per pair & Parameters\\
\midrule
Exact statistic & all $n$ points & none & $O(n^2d)$ & kernel width\\
Linear-time, block, incomplete & all $n$ points & none & $O(nd)$ to $O(n^{3/2}d)$ & block size or design\\
Random Fourier features & $D$ numbers, dense & $O(nDd)$ & $O(D)$ & $D$, kernel width, random draw\\
Efficient match kernel & $D$ numbers & $O(nDd+D^2)$ & $O(D)$ & $D$, learned basis\\
Nystr\"om, pooled landmarks & $\ell$ numbers, valid for one pair & $O(n\ell^2)+O(\ell^3)$ & $O(\ell)$ & $\ell$, ridge level\\
ME and SCF tests & nothing reusable & none & $O(J^3+J^2n+dJn)$ & $J$, locations, width\\
Coresets (CTT) & about $2^g\sqrt n$ points & near-linear in $n$ & $O(4^gnd)$ & $g$, bin count, auxiliary kernel\\
AMRep & $m$ numbers & $O(nmd)+O(m^2)$ & $O(m)$ & $\gamma$ and the landmarks; for a cover, $\varepsilon$ sets $m$\\
\bottomrule
\end{tabularx}
\caption{Storage, cost and parameters of the estimators of Section~\ref{sec:families}.}\label{tab:cost}
\end{table}

\subsection{Error statements}

Table~\ref{tab:errors} lists what each source proves about the error.

\begin{table}[H]
\centering\small
\begin{tabularx}{\textwidth}{@{}>{\raggedright\arraybackslash}p{3.4cm} Y >{\raggedright\arraybackslash}p{3.3cm}@{}}
\toprule
Method & Statement & Nature\\
\midrule
Exact, biased~\cite{gretton2012kernel} & deviation from population MMD at most
$2(\sqrt{\kappa/n_1}+\sqrt{\kappa/n_2})+t$, tail $2\exp\bigl(-t^2n_1n_2/(2\kappa(n_1+n_2))\bigr)$ & sampling only\\
Random features, one pair~\cite{sutherland2015error} & tail $2\exp(-Dt^2/128)$ for the squared MMD; mean error at most
$8\sqrt{2\pi/D}$ & random over features, two-sided\\
Random features, uniform~\cite{zhao2015fastmmd} & $2^{12}\bigl(\sigma_p\diam(M)/t\bigr)^2\exp\bigl(-Dt^2/(64(d+2))\bigr)$ &
random, two-sided, dimension enters\\
Efficient match kernel~\cite{bo2009emk} & none proved & not applicable\\
Nystr\"om, own landmarks~\cite{chatalic2022nystrom} & error of order $n^{-1/2}$ with about $\sqrt n\log\sqrt n$
landmarks & random over landmarks\\
Nystr\"om, pooled landmarks~\cite{chatalic2025permutation} & at most
$10\,\kappa^{1/2}\sqrt{\log(8/\delta)}\,(n_1^{-1/2}+n_2^{-1/2})$ & random, two-sided, needs spectral decay\\
Reference-set MMD~\cite{cloninger2018reference} & proportional to MMD, through diffusion and weights &
deterministic, no whitening\\
ME and SCF tests~\cite{chwialkowski2015fast} & random metric; no bound that relates it to MMD & not applicable\\
Coresets (CTT)~\cite{domingo2023ctt} & $R/(2^g\sqrt{n_1})+R/(2^g\sqrt{n_2})$ against the empirical MMD & random over
compression\\
AMRep (Chapter~\ref{ch:guarantees}) & $0\le\MMD^2-\dL^2\le(\rho_1+\rho_2)^2$ for any shared landmarks, and at most
$4(1-e^{-2\gamma\varepsilon^2})$ for samples covered at radius $\varepsilon$ & deterministic, one-sided, computable\\
\bottomrule
\end{tabularx}
\caption{Error statements of the estimators of Section~\ref{sec:families}.}\label{tab:errors}
\end{table}

\section{Standing of AMRep}\label{sec:standing}

\subsection{Shared with prior work}

The representation is the set-level feature of~\cite{bo2009emk}, and the estimator is the Nystr\"om mean embedding
of~\cite{chatalic2022nystrom}. Neither the feature map nor the
projection is therefore a contribution of AMRep. What~\cite{kohout2018amrep} added is the derivation from MMD, a landmark set that is
fixed and shared by all samples, with the cover as its construction, and a first application, to network traffic.

\subsection{Distinctive properties}

Two properties are not found in the other sources. First, the error statement is deterministic, one-sided and
computable per sample (Theorems~\ref{thm:exact} and~\ref{thm:cert}). It holds for every landmark set, so it applies
equally to the features of~\cite{bo2009emk}, for which no bound had been proved, and to landmarks drawn uniformly
from pooled data; the landmark analyses of~\cite{chatalic2022nystrom,chatalic2025permutation} are probabilistic and
two-sided. Second, the landmark set is fixed in advance and shared, so embeddings computed at different times stay
comparable, can be updated online and can be merged; the pooled-landmark statistic
of~\cite{chatalic2025permutation} is defined for one pair. Random-feature embeddings have the second property and
not the first.

A third property belongs to the cover alone: it bounds the certificate of every covered sample before any sample is
seen, including rare ones, where learned or leverage-score landmarks control an average
(Remark~\ref{rem:landmarks}). The bound is sharp, but at affordable radii it is weak (Section~\ref{sec:error}), and
on the real data of Chapter~\ref{ch:comparison} it did not show as a smaller error for the samples that are approximated
worst (Section~\ref{sec:cmp-landmarks}).

\subsection{Where each estimator is preferable}

For one pair of large samples with a calibrated decision, the Nystr\"om permutation test, Compress Then Test or the
ME test are designed for the purpose. AMRep offers no null distribution, and its distance underestimates MMD by
construction.

For many samples that are compared with one another, the choice is between a landmark embedding and random
features, and their error statements differ in kind. The random-feature bound for a fixed pair has no dimension term
and does not depend on where the data lie. The error of a landmark embedding is governed by how well the landmarks
resolve the data at the scale of the kernel width. That takes a number of landmarks that grows exponentially with
the intrinsic dimension of the data (Proposition~\ref{prop:coversize}), and it presupposes training data that
represent the samples to come. Chapters~\ref{ch:validation} to~\ref{ch:comparison} measure which of the two is
closer to MMD at equal vector length, and Chapter~\ref{ch:conclusions} states the outcome: the certificate decides.
On real data, a mean certificate of fresh samples of at most $0.15$ went with AMRep being the closer one in every
case, and a certificate above $0.3$ with random features being the closer one in $190$ of $197$ cases with
cover or $k$-means landmarks (Table~\ref{tab:zones}); the synthetic data separate the two ranges in the same way (Section~\ref{sec:budget}).

\chapter{Numerical validation}\label{ch:validation}

Every statement of Chapter~\ref{ch:guarantees} held in every case tried. On the data of this chapter, Gaussian
mixtures in one to five dimensions with a cover of $2{,}400$ training points, the AMRep distance reproduced the
squared MMD to about $1\%$ or better for $\gamma\varepsilon^2\le1/4$. That radius is a property of these data and not
an operating point for others: what the accurate cases share is a certificate $\rho$ of at most about $0.1$, and on
real data the same radius gave certificates between $0.04$ and $0.53$ (Chapter~\ref{ch:comparison}). The data of
this chapter are synthetic; no real data were used.

\section{Set-up}

All checks use $\gamma=1$, landmarks from the greedy cover (Algorithm~1 of~\cite{kohout2018amrep}), and synthetic
classes that are three-component Gaussian mixtures in $\R^d$; every sample is drawn from the mixture of its class.
They ran in NumPy with a jitter of $10^{-10}$ on the diagonal of $K$,
which Remark~\ref{rem:cert}(c) covers. Section~\ref{sec:val-repro} names the script behind each table.

\section{Bounds}\label{sec:val-bounds}

For $d\in\{1,2,3,5\}$: six classes, $2{,}400$ training points, covers for seven values of
$\gamma\varepsilon^2$, and $300$ pairs of samples of $10$--$200$ points, once drawn from the training points
(covered) and once drawn fresh. In all $16{,}800$ pairs the error was non-negative and below the certificate of
Theorem~\ref{thm:cert}; the largest ratio of error to certificate was $0.41$. The a priori bound $4\eta^2$ of
Corollary~\ref{cor:cover} was never exceeded either, including for fresh samples, where it is not guaranteed. The
inequality $\lambda_{\min}(K)\le\min_j1/(K^{-1})_{jj}$ of Theorem~\ref{thm:tradeoff} held for all $28$ landmark sets.
Table~\ref{tab:gap} gives the size of the error.

\begin{table}[H]
\centering\small
\begin{tabular}{@{}l rrrr @{\qquad} rrrr @{\qquad} rrrr@{}}
\toprule
 & \multicolumn{4}{c}{median $(\MMD^2-\dL^2)/\MMD^2$} & \multicolumn{4}{c}{$\operatorname{cond}_2(K)$} & \multicolumn{4}{c}{$|\cL|$}\\
$\gamma\varepsilon^2$ & $d{=}1$ & $2$ & $3$ & $5$ & $d{=}1$ & $2$ & $3$ & $5$ & $d{=}1$ & $2$ & $3$ & $5$\\
\midrule
$1/16$ & $4\mathrm{e}{-}10$ & $2\mathrm{e}{-}8$ & $5\mathrm{e}{-}7$ & $1\mathrm{e}{-}5$ & $4\mathrm{e}8$ & $2\mathrm{e}11$ & $6\mathrm{e}9$ & $2\mathrm{e}6$ & 19 & 265 & 939 & 2307\\
$1/8$  & $1\mathrm{e}{-}4$ & $5\mathrm{e}{-}6$ & $3\mathrm{e}{-}5$ & $1\mathrm{e}{-}4$ & $7\mathrm{e}3$ & $3\mathrm{e}6$ & $4\mathrm{e}6$ & $2\mathrm{e}5$ & 12 & 160 & 568 & 2052\\
$1/4$  & $0.012$ & $5\mathrm{e}{-}4$ & $7\mathrm{e}{-}4$ & $0.002$ & $52$ & $4\mathrm{e}3$ & $1\mathrm{e}4$ & $9\mathrm{e}3$ & 8 & 91 & 288 & 1460\\
$1/2$  & $0.052$ & $0.011$ & $0.016$ & $0.017$ & $5.5$ & $70$ & $159$ & $317$ & 6 & 51 & 145 & 795\\
$1$    & $0.27$ & $0.17$ & $0.13$ & $0.10$ & $2.2$ & $5.1$ & $8.2$ & $18$ & 5 & 27 & 65 & 360\\
$2$    & $0.31$ & $0.37$ & $0.35$ & $0.40$ & $1.1$ & $1.7$ & $1.9$ & $2.4$ & 3 & 13 & 29 & 133\\
$4$    & $0.69$ & $0.48$ & $0.68$ & $0.72$ & $1.0$ & $1.1$ & $1.1$ & $1.1$ & 2 & 8 & 14 & 41\\
\bottomrule
\end{tabular}
\caption{Covered samples, $\gamma=1$. Relative error of the squared distance, condition number of $K$ and number of
landmarks.}\label{tab:gap}
\end{table}

Three readings, for these data. For $\gamma\varepsilon^2\le1/4$ the AMRep distance reproduces $\MMD^2$ to about $1\%$ or
better; at that value the median certificate $(\rho_1+\rho_2)^2$ was $0.011$--$0.048$, that is $\rho\approx0.05$--$0.11$,
the size of $n^{-1/2}$ for $n\approx80$--$400$. For $\gamma\varepsilon^2\ge1$ at least a tenth of $\MMD^2$ is lost in
the median and $K$ approaches the identity, so the embedding is then a smoothed histogram on the cover and no longer
an approximation of MMD. At $\gamma\varepsilon^2=1/8$ the condition number already exceeds $10^5$ for $d\ge2$, and at
$1/16$ it exceeds $10^6$ in every dimension, without a gain that sampling noise would leave visible.

For fresh samples in $d=5$ the median relative error stays at $0.9$--$1.5\%$ for all $\gamma\varepsilon^2\le1/4$,
because $44$--$93\%$ of fresh points are farther than $\varepsilon$ from every landmark: a cover of $2{,}400$ training
points does not cover new data in five dimensions at these radii. The guarantee for unseen samples is therefore the
certificate, which stayed valid, and not $\varepsilon$.

A nested refinement (landmarks for $\gamma\varepsilon^2=1/4$ added to those for $\gamma\varepsilon^2=1$, $d=2$) gave
$d_{\cL_1}^2\le d_{\cL_2}^2\le\MMD^2$ in all $300$ pairs, as Theorem~\ref{thm:exact} requires, and the difference
$d_{\cL_2}^2-d_{\cL_1}^2$ recovered a median $99.5\%$ (minimum $89\%$) of the true error of the coarse set; refinement
on a sample is a practical estimate of the error where the certificate is too conservative. For the two-point
configuration of Proposition~\ref{prop:sharp}(ii) the computed ratio to the bound was $0.990$, $0.952$, $0.803$ and
$0.568$ at $\gamma\varepsilon^2=0.01$, $0.05$, $0.25$ and $1$.

\section{Fidelity in nearest-neighbour search}\label{sec:val-knn}

Eight classes in $d=2$, $40$ database and $40$ query samples per class, five repetitions, landmarks from the
database points only. Sample sizes were class-dependent ($5$--$15$ points for four classes, $50$--$200$ for the
other four), log-uniform on $[5,200]$ for all, or equal ($n=50$). A query is assigned the class of its nearest
database sample.

\begin{table}[H]
\centering\small\setlength{\tabcolsep}{4.5pt}
\begin{tabular}{@{}l ccc c@{}}
\toprule
 & \multicolumn{3}{c}{1-NN accuracy, mean (s.d.)} & same nearest neighbour\\
distance & class-dependent & log-uniform & equal & as exact MMD\\
\midrule
exact MMD, plain estimate                       & 0.979 (0.011) & 0.987 (0.007) & 1.000 (0.000) & --\\
AMRep, $\gamma\varepsilon^2=1/4$                & 0.979 (0.011) & 0.987 (0.007) & 1.000 (0.000) & 0.995--0.996\\
$\varphi$ without $K^{-1}$, $\gamma\varepsilon^2=1/4$ & 0.976 (0.011) & 0.979 (0.010) & 0.999 (0.001) & 0.64--0.67\\
AMRep, $\gamma\varepsilon^2=4$                  & 0.954 (0.012) & 0.943 (0.010) & 0.996 (0.005) & 0.20--0.25\\
$\varphi$ without $K^{-1}$, $\gamma\varepsilon^2=4$   & 0.954 (0.012) & 0.942 (0.010) & 0.996 (0.005) & 0.20--0.25\\
\midrule
exact MMD, unbiased                             & 0.777 (0.143) & 0.953 (0.020) & 1.000 (0.000) & 0.05--0.90\\
AMRep corrected, $\gamma\varepsilon^2=1/4$      & 0.776 (0.143) & 0.953 (0.020) & 1.000 (0.000) & 0.05--0.89\\
\bottomrule
\end{tabular}
\caption{Synthetic $k$-NN. Last column: share of queries whose nearest neighbour is the one chosen by exact MMD with
the plain estimate, range over the three size settings.}\label{tab:knn}
\end{table}

At $\gamma\varepsilon^2=1/4$ AMRep picks the same neighbour as exact MMD for more than $99\%$ of queries. The
step $K^{-1}$ is what makes it MMD: without it only about two thirds of the neighbours agree. At $\gamma\varepsilon^2=4$
the step makes no difference, a fifth to a quarter of the neighbours agree with MMD, and accuracy is $2.5$--$4.4$ points
lower where sizes vary. The lifted Euclidean search of Proposition~\ref{prop:size}(iii) returned the corrected nearest
neighbour for all queries.

\section{The sample-size term}\label{sec:val-size}

Candidates were ranked by $\norm{s_i-s_j}^2-\lambda c_j$: $\lambda=0$ is the plain distance, $\lambda=1$ the unbiased
one of Proposition~\ref{prop:size}, and $\lambda=-1$ adds the term once more.

\begin{table}[H]
\centering\small
\begin{tabular}{@{}l ccc ccc@{}}
\toprule
 & \multicolumn{3}{c}{class-dependent sizes} & \multicolumn{3}{c}{log-uniform sizes}\\
ranking rule & all & $n\le15$ & $n>15$ & all & $n\le15$ & $n>15$\\
\midrule
$\lambda=-1$   & 0.938 & 0.876 & 1.000 & 0.985 & 0.956 & 0.999\\
$\lambda=-0.5$ & 0.964 & 0.929 & 1.000 & 0.984 & 0.952 & 1.000\\
$\lambda=0$ (plain estimate) & 0.979 & 0.959 & 1.000 & 0.987 & 0.960 & 1.000\\
$\lambda=0.25$ & 0.981 & 0.961 & 1.000 & 0.981 & 0.943 & 1.000\\
$\lambda=0.5$  & 0.952 & 0.960 & 0.945 & 0.969 & 0.925 & 0.991\\
$\lambda=1$ (unbiased) & 0.776 & 0.940 & 0.612 & 0.953 & 0.900 & 0.978\\
\midrule
pooled class prototype & 0.971 & 0.941 & 1.000 & 0.982 & 0.949 & 0.998\\
\bottomrule
\end{tabular}
\caption{1-NN accuracy of AMRep ($\gamma\varepsilon^2=1/4$) by query size, mean of five repetitions. The last row
merges all database samples of a class into one embedding.}\label{tab:lam}
\end{table}

The unbiased ranking loses most where large queries meet small candidates of another class ($0.612$ against $1.000$).

\section{Dependent observations}\label{sec:val-dep}

The observations of a sample were emitted by a two-state Markov chain with stay probability $a$; each state has its
own Gaussian emission. There are $2{,}000$ samples per row.

\begin{table}[H]
\centering\small
\begin{tabular}{@{}cc ccc c c@{}}
\toprule
$a$ & $n$ & $\E\norm{s(X)-s(\bar P)}^2$ & i.i.d.\ value $v/n$ & Markov prediction & $n_{\mathrm{eff}}$ & mean $c_X$\\
\midrule
0.5  & 20  & 0.0375 & 0.0363 & 0.0363 & 19.4 & 0.0362\\
0.5  & 100 & 0.0073 & 0.0073 & 0.0073 & 99.4 & 0.0073\\
0.8  & 20  & 0.0653 & 0.0363 & 0.0664 & 11.1 & 0.0347\\
0.8  & 100 & 0.0137 & 0.0073 & 0.0140 & 53.1 & 0.0072\\
0.95 & 20  & 0.1510 & 0.0363 & 0.1521 & 4.8  & 0.0303\\
0.95 & 100 & 0.0443 & 0.0073 & 0.0444 & 16.4 & 0.0069\\
\bottomrule
\end{tabular}
\caption{Sampling error of the embedding under dependence. The Markov prediction is Theorem~\ref{thm:sampling}(b)
evaluated for the chain; $a=0.5$ is the i.i.d.\ case.}\label{tab:dep}
\end{table}

The average of the embeddings over the $2{,}000$ samples matched $s(\bar P)$ to within Monte Carlo error in every row
(distance $0.003$--$0.012$). It did so also for samples that are not identically distributed, three observations from
one distribution followed by $17$ from another (distance $0.005$; variance $0.0222$ against the exact $0.0221$ and the
bound $1/n=0.05$); in the traffic application this is the pattern of a handshake followed by data. Under positive
dependence $c_X$ underestimates the sampling variance, so the correction of Proposition~\ref{prop:size} is exact only
for independent observations.

\section{Comparison with random Fourier features}\label{sec:val-rff}

At equal vector length AMRep was far more accurate than random Fourier features in low dimension, and the advantage
shrank with dimension and for unseen data. Table~\ref{tab:rff} repeats the experiment of Section~\ref{sec:val-bounds}
with random-feature mean vectors~\cite{sutherland2015error} in place of AMRep embeddings.

\begin{table}[H]
\centering\small
\begin{tabular}{@{}cr cc cc c@{}}
\toprule
 & & \multicolumn{2}{c}{covered samples} & \multicolumn{2}{c}{fresh samples} & covered samples\\
$d$ & $m$ & AMRep & RFF, $D=m$ & AMRep & RFF, $D=m$ & RFF, $D=4096$\\
\midrule
1 & 8     & $0.012$              & $0.449$ & $0.011$              & $0.446$ & $0.018$\\
2 & 91    & $5\mathrm{e}{-}4$    & $0.080$ & $8\mathrm{e}{-}4$    & $0.085$ & $0.012$\\
3 & 288   & $7\mathrm{e}{-}4$    & $0.050$ & $0.0014$             & $0.053$ & $0.016$\\
5 & 1460  & $0.0019$             & $0.042$ & $0.015$              & $0.041$ & $0.024$\\
\bottomrule
\end{tabular}
\caption{Median $|\text{estimate}-\MMD^2|/\MMD^2$ over $300$ pairs at $\gamma\varepsilon^2=1/4$. Random Fourier
features (RFF): mean over five draws of the frequencies.}\label{tab:rff}
\end{table}

At $\gamma\varepsilon^2=1$ the two were of the same order ($0.10$--$0.27$ for AMRep against $0.06$--$0.43$ for random
features of equal length, covered samples). In the 1-NN task of Section~\ref{sec:val-knn}, AMRep with about $89$
landmarks returned the neighbour of exact MMD for $99.5\%$ of queries; random features did so for $72$--$74\%$ at equal
length, $91\%$ at $D=1024$ and $96\%$ at $D=4096$. Classification accuracy did not differ ($0.979$--$0.988$ for all),
which says that the task was easy, not that fidelity is irrelevant. The error of random features is two-sided, whereas
the AMRep values in the table are underestimates by Theorem~\ref{thm:exact}. In the traffic application, the
thesis~\cite{kohout2019thesis} reports an accuracy of $67.19\%$ for AMRep against $63.03\%$ for FastMMD on the Any-P data
of~\cite{kohout2018amrep} (Table~7.1 there).

\section{Reproducing the numbers}\label{sec:val-repro}

The scripts are in the folder \texttt{experiments/} of the repository of this report; each prints the numbers of the corresponding section and
writes a table to \texttt{experiments/results/}.

\begin{center}\small
\begin{tabularx}{\textwidth}{@{}l Y@{}}
\toprule
Script & Produces\\
\midrule
\texttt{experiments/exp1\_bounds.py} & Section~\ref{sec:val-bounds}, Table~\ref{tab:gap}\\
\texttt{experiments/exp2\_knn.py} & Section~\ref{sec:val-knn}, Table~\ref{tab:knn}\\
\texttt{experiments/exp3\_samplesize\_dependence.py} & Sections~\ref{sec:val-size} and~\ref{sec:val-dep},
Tables~\ref{tab:lam} and~\ref{tab:dep}; nested refinement; sharpness\\
\texttt{experiments/exp4\_rff.py} & Section~\ref{sec:val-rff}, Table~\ref{tab:rff}\\
\bottomrule
\end{tabularx}
\end{center}

\chapter{Dimension, landmark count and sparsity}\label{ch:dimension}

A cover needs a number of landmarks that grows exponentially with the dimension of the data. This chapter asks what
that means in practice, and it keeps two questions apart: what a cover costs, and how accurate the embedding is. On
cost, the dimension that counts is the intrinsic dimension of the data at the scale of the kernel width, not the
number of coordinates, and a cover never needs more landmarks than there are training points. On accuracy, the size
of a cover is no guide. With a fixed number of landmarks the approximation degrades gradually as the dimension
grows, and the certificate reports by how much. Where the landmark set is large because the data are spread out over
many kernel widths, truncation to nearby landmarks keeps the cost per sample independent of its size. Where the data
are full-dimensional at the scale of the kernel, neither truncation nor any other device examined here restores the
accuracy. The numbers of this chapter are produced by
\texttt{experiments/exp5\_dimension.py} (Tables~\ref{tab:coversize} and~\ref{tab:budget}) and
\texttt{experiments/exp6\_sparsity.py} (Tables~\ref{tab:extent} to~\ref{tab:digits}).

\section{What grows with the dimension}\label{sec:dim-count}

The greedy cover (Algorithm~1 of~\cite{kohout2018amrep}) visits the training points in turn and makes a point a
landmark when it is farther than $\varepsilon$ from all landmarks chosen so far.

\begin{proposition}[size of the greedy cover]\label{prop:coversize}
Let $\cL$ be the greedy cover with radius $\varepsilon$ of $N$ training points in $\R^d$.
\begin{enumerate}[label=(\roman*)]
\item The landmarks are training points, so $m\le N$; every training point is within $\varepsilon$ of $\cL$; and any two
landmarks are more than $\varepsilon$ apart.
\item Let $A$ be a ball of radius $R$ in an affine subspace of dimension $k$, and let all training points lie within
distance $\delta<\varepsilon/2$ of $A$. Then, with $\varepsilon':=\sqrt{\varepsilon^2-4\delta^2}$,
\[
m\le\Bigl(1+\frac{2(R+\delta)}{\varepsilon'}\Bigr)^{k}.
\]
If the training points lie within $\delta$ of a union of such sets, $m$ is at most the sum of their bounds.
\end{enumerate}
\end{proposition}
\begin{proof}
(i) is the rule of the algorithm. (ii) Let $P$ be the orthogonal projection onto the affine subspace of $A$. A
landmark $l$ satisfies $\norm{l-Pl}\le\delta$, so for two landmarks
$\norm{Pl-Pl'}^2=\norm{l-l'}^2-\norm{(l-Pl)-(l'-Pl')}^2>\varepsilon^2-4\delta^2$. As $P$ does not increase distances and
fixes $A$, each $Pl$ lies within $\delta$ of $A$. The $k$-dimensional balls of radius $\varepsilon'/2$ around the
projected landmarks are therefore disjoint and contained in a $k$-dimensional ball of radius
$R+\delta+\varepsilon'/2$; comparing volumes gives $m(\varepsilon'/2)^k\le(R+\delta+\varepsilon'/2)^k$. For a union, assign
each landmark to one set that it is close to.
\end{proof}

\begin{proposition}[landmarks within reach of an observation]\label{prop:reach}
In the setting of Proposition~\ref{prop:coversize}(ii) let $\tau\in(0,1)$ and
$r_\tau:=\sqrt{\log(1/\tau)/\gamma}$. For every $x\in\R^d$, the number of landmarks with $k(l,x)\ge\tau$ is at most
\[
\Bigl(1+\frac{2r_\tau}{\varepsilon'}\Bigr)^{k},
\qquad\text{which for }\delta=0\text{ equals }\Bigl(1+2\sqrt{\log(1/\tau)/(\gamma\varepsilon^2)}\Bigr)^{k}.
\]
The bound does not depend on $m$, on $N$ or on $R$.
\end{proposition}
\begin{proof}
$k(l,x)\ge\tau$ means $\norm{l-x}\le r_\tau$, so the projections of these landmarks lie in the $k$-dimensional ball
of radius $r_\tau$ around $Px$ and are more than $\varepsilon'$ apart; compare volumes as before.
\end{proof}

The two statements separate three quantities that the phrase ``exponential in the dimension'' runs together.
\begin{itemize}[leftmargin=*]
\item \textbf{The ambient dimension $d$ does not enter.} Coordinates that carry no more than noise below
$\varepsilon/2$ add no landmarks.
\item \textbf{The landmark count $m$} is exponential in the intrinsic dimension $k$, with a base that is the radius
of the data measured in units of $\varepsilon$. It grows with the extent of the data: more clusters, more classes or
a wider range mean more landmarks. It never exceeds the number of training points.
\item \textbf{The number of landmarks that one observation sees} is exponential in $k$ as well, but its base depends
only on $\tau$ and $\gamma\varepsilon^2$ and not on the extent of the data. It is this number that truncation exploits
(Section~\ref{sec:sparse}).
\end{itemize}
Both bounds are worst-case packing bounds and far above the counts that occur; their content is what they do and do
not depend on.

Table~\ref{tab:coversize} shows the first two points on synthetic data. On the left, mixtures of intrinsic dimension
$k$ are embedded isometrically in $\R^d$ and perturbed by noise of norm about $0.1$ in all coordinates: the cover in
$100$ dimensions is at most $12\%$ larger than in $k$ dimensions. On the right the data fill all $d$ dimensions,
with coordinates scaled so that pairwise distances keep their scale. At $\gamma\varepsilon^2=1/4$ the cover then grows
from $91$ landmarks to $2{,}399$ of the $2{,}400$ training points, because in $50$ dimensions the nearest neighbour
of a point is at distance $0.69$, farther than $\varepsilon=0.5$. This is the case in which the exponential growth bites: when the data are full-dimensional at the scale of the kernel width, no landmark set
smaller than the training set gives the uniform guarantee of the cover. At $\gamma\varepsilon^2=1$ the count stays
between $29$ and $154$ in all dimensions.

\begin{table}[H]
\centering\small
\begin{tabular}{@{}lrrrr@{\hspace{2.5em}}lrrrr@{}}
\toprule
\multicolumn{5}{@{}l}{intrinsic dimension $k$, ambient dimension $d$} & \multicolumn{5}{l@{}}{isotropic data in $\R^d$}\\
 & \multicolumn{4}{c}{$m$ at $\gamma\varepsilon^2=1/4$} & & \multicolumn{3}{c}{$m$ at $\gamma\varepsilon^2=$} & nearest\\
$k$ & $d=k$ & $10$ & $30$ & $100$ & $d$ & $1/4$ & $1/2$ & $1$ & neighbour\\
\midrule
2 & 91 & 98 & 96 & 99 & 2 & 91 & 47 & 29 & 0.04\\
3 & 295 & 312 & 329 & 314 & 5 & 647 & 267 & 91 & 0.27\\
5 & 1450 & 1500 & 1530 & 1532 & 10 & 1214 & 416 & 123 & 0.41\\
 & & & & & 20 & 2183 & 915 & 154 & 0.58\\
 & & & & & 50 & 2399 & 1651 & 130 & 0.69\\
\bottomrule
\end{tabular}
\caption{Size of the greedy cover of $2{,}400$ training points, $\gamma=1$. Last column: median distance from a
training point to its nearest neighbour.}\label{tab:coversize}
\end{table}

\section{A landmark budget on full-dimensional data}\label{sec:budget}

When the cover is out of reach, the landmark count can simply be capped. Table~\ref{tab:budget} does this on the
isotropic data of Table~\ref{tab:coversize} for two tasks with eight classes: in the first, all classes share six
Gaussian components and differ in the mixture weights; in the second, every class has three components of its own.
A farthest-point cover with exactly $m$ landmarks is built on the database points, and AMRep is compared with exact
MMD and with random Fourier features of length $m$ on $240$ database and $240$ query samples of $50$ points.

\begin{table}[H]
\centering\small
\setlength{\tabcolsep}{4.5pt}
\begin{tabular}{@{}rr rrrrr rrrrr@{}}
\toprule
 & & \multicolumn{5}{c}{6 components shared by all classes} & \multicolumn{5}{c}{3 components per class}\\
 & & & & & \multicolumn{2}{c}{same NN} & & & & \multicolumn{2}{c}{same NN}\\
$d$ & $m$ & $\gamma\varepsilon^2$ & $\rho$ & loss & AMRep & RFF & $\gamma\varepsilon^2$ & $\rho$ & loss & AMRep & RFF\\
\midrule
5 & 128 & 0.74 & 0.41 & 0.108 & 0.856 & 0.588 & 1.13 & 0.60 & 0.247 & 0.656 & 0.624\\
5 & 512 & 0.30 & 0.12 & 0.006 & 0.981 & 0.799 & 0.47 & 0.23 & 0.014 & 0.953 & 0.801\\
5 & 2048 & 0.11 & 0.02 & 0.000 & 1.000 & 0.871 & 0.18 & 0.05 & 0.000 & 1.000 & 0.879\\
10 & 128 & 1.06 & 0.61 & 0.226 & 0.700 & 0.472 & 1.57 & 0.78 & 0.418 & 0.525 & 0.556\\
10 & 512 & 0.58 & 0.36 & 0.058 & 0.896 & 0.678 & 0.81 & 0.53 & 0.090 & 0.804 & 0.726\\
10 & 2048 & 0.30 & 0.16 & 0.008 & 0.989 & 0.814 & 0.40 & 0.28 & 0.011 & 0.928 & 0.851\\
20 & 128 & 1.08 & 0.66 & 0.240 & 0.638 & 0.439 & 1.45 & 0.80 & 0.346 & 0.399 & 0.475\\
20 & 512 & 0.71 & 0.48 & 0.099 & 0.838 & 0.642 & 0.91 & 0.63 & 0.104 & 0.621 & 0.665\\
20 & 2048 & 0.46 & 0.31 & 0.033 & 0.940 & 0.808 & 0.56 & 0.45 & 0.025 & 0.849 & 0.844\\
50 & 128 & 1.12 & 0.74 & 0.245 & 0.576 & 0.346 & 1.28 & 0.82 & 0.322 & 0.375 & 0.336\\
50 & 512 & 0.88 & 0.62 & 0.138 & 0.757 & 0.549 & 0.98 & 0.72 & 0.118 & 0.532 & 0.556\\
50 & 2048 & 0.67 & 0.48 & 0.071 & 0.876 & 0.767 & 0.72 & 0.58 & 0.043 & 0.751 & 0.754\\
\bottomrule
\end{tabular}
\caption{A landmark budget on isotropic data, $\gamma=1$, mean of three repetitions. $\gamma\varepsilon^2$: squared
covering radius reached with $m$ landmarks; $\rho$: mean certificate of the query samples; loss: median of
$(\MMD^2-\dL^2)/\MMD^2$; same NN: share of queries with the nearest neighbour of exact MMD.}\label{tab:budget}
\end{table}

The budget buys less resolution as the dimension grows: in the first task, $512$ landmarks reach a covering radius
of $\gamma\varepsilon^2=0.30$ in five dimensions and of $0.88$ in fifty, and in fifty dimensions even $2{,}048$
landmarks stay at $0.67$ and $0.72$ in the two tasks. The loss of squared MMD grows accordingly, but gradually: with
$2{,}048$ landmarks it is below $0.1\%$ in five dimensions and reaches $1.1\%$, $3.3\%$ and $7.1\%$ in $10$, $20$
and $50$. In two dimensions, which the
table omits, all three budgets reproduce exact MMD.

How AMRep compares with random features of the same length depends on how many landmarks fall on each part of the
data. With six components, AMRep returns the neighbour of exact MMD more often than random features in every row,
by $11$ to $27$ points. With $24$ components it is ahead in five and ten dimensions for $m\ge512$ and within eight
points of random features, in either direction, from twenty dimensions on.

The error of random features does not depend on the dimension: its median relative size is $0.07$ to $0.09$ at
length $128$, $0.03$ to $0.04$ at $512$ and about $0.02$ at $2{,}048$ in every row. It is smaller than the loss of
AMRep from ten dimensions on at $m=512$ and from twenty on at $m=2{,}048$. Even so, AMRep agrees with exact MMD on
the nearest neighbour more often in the first task, for example for $83.8\%$ of the queries against $64.2\%$ at
$d=20$ and $m=512$, where its loss is $9.9\%$ and the error of random features $3.7\%$. A plausible reason is that
the error of AMRep is one-sided and similar for neighbouring pairs, while that of random features changes sign from
pair to pair; this explanation was not tested.

Read by the certificate, the comparison has a simple pattern. Over the thirty configurations of this experiment,
those of the table and the six in two dimensions, AMRep is closer to MMD than random features of the same length in
all twelve with $\rho\le0.28$, where it loses at most $1.4\%$, and farther in all eighteen with $\rho\ge0.31$.

The 1-NN accuracy is hardly affected. In the first task it differs from that of exact MMD by less than $0.01$ for
AMRep and less than $0.02$ for random features over all rows; in the second task all three methods classify every query
correctly.

\section{Sparsity by truncation}\label{sec:sparse}

A Gaussian kernel value is negligible for landmarks that are several kernel widths away from an observation, so most
entries of $\kL(x)$ are close to zero when the landmarks spread over many kernel widths. Two ways of using this are
analysed: setting small kernel values to zero and proceeding as before, and projecting each observation onto its
nearest landmarks only.

\begin{proposition}[thresholding before whitening]\label{prop:threshold}
For $\tau\in(0,1)$ let $\tilde k_\cL(x)$ be $\kL(x)$ with all entries below $\tau$ set to zero, and put
$\tilde\varphi(X):=\frac1n\sum_i\tilde k_\cL(x_i)$, $\tilde s(X):=W\tilde\varphi(X)$ and
$\tilde d(X,Y):=\norm{\tilde s(X)-\tilde s(Y)}$.
\begin{enumerate}[label=(\roman*)]
\item $\tilde\varphi(X)$ has at most $\sum_i\#\{l\in\cL:k(l,x_i)\ge\tau\}$ non-zero entries, which
Proposition~\ref{prop:reach} bounds independently of $m$.
\item With $e(X):=\varphi(X)-\tilde\varphi(X)$,
\[
\bigl|\tilde d(X,Y)-\dL(X,Y)\bigr|\le\frac{\norm{e(X)}_2+\norm{e(Y)}_2}{\sqrt{\lambda_{\min}(K)}}
\le2\tau\sqrt{\frac{m}{\lambda_{\min}(K)}} .
\]
\end{enumerate}
\end{proposition}
\begin{proof}
(i) An entry of $\tilde\varphi(X)$ is non-zero only if some observation has a kernel value of at least $\tau$ there.
(ii) $\norm{s(X)-\tilde s(X)}^2=e(X)^\top K^{-1}e(X)\le\norm{e(X)}_2^2/\lambda_{\min}(K)$, the entries of $e(X)$ lie in
$[0,\tau)$, and the triangle inequality gives the claim.
\end{proof}

The factor $\lambda_{\min}(K)^{-1/2}$ is the weak point of this variant. By Theorem~\ref{thm:tradeoff},
$\lambda_{\min}(K)$ is small exactly where the cover is fine enough to approximate MMD well, so the threshold has to
shrink with the conditioning of $K$; Section~\ref{sec:sparse-meas} shows errors of several hundred per cent when it does
not. Two further properties are lost or kept: $\tilde d$ is no longer a lower bound on MMD, and the whitening step
still needs the $m\times m$ factor $W$, so the truncation saves storage and kernel evaluations but not the global
matrix.

\begin{proposition}[local projection]\label{prop:local}
Let $S(x)\subset\cL$ be a non-empty set of landmarks that is chosen by a fixed rule and contains a landmark nearest
to $x$, for example the $b$ landmarks nearest to $x$. Let $\alpha(x)\in\R^m$ be zero outside $S(x)$ and equal to
$K_{S(x)}^{-1}k_{S(x)}(x)$ on $S(x)$, where $K_S$ and $k_S$ denote $K$ and $\kL$ restricted to $S$; then
$\sum_l\alpha_l(x)k_l$ is the projection of $k_x$ onto the span of the landmarks in $S(x)$. For a sample put
\begin{gather*}
a(X):=\frac1n\sum_{i}\alpha(x_i),\qquad f_X:=\sum_{l\in\cL}a_l(X)\,k_l,\\
d_{\mathrm{loc}}(X,Y):=\norm{f_X-f_Y}=\sqrt{\bigl(a(X)-a(Y)\bigr)^{\top}K\bigl(a(X)-a(Y)\bigr)},
\end{gather*}
and $\rho_{\mathrm{loc}}(X)^2:=1-\frac1n\sum_i k_{S(x_i)}(x_i)^\top K_{S(x_i)}^{-1}k_{S(x_i)}(x_i)$.
\begin{enumerate}[label=(\roman*)]
\item $d_{\mathrm{loc}}$ is a pseudo-metric on samples, and
$\bigl|\MMD(X,Y)-d_{\mathrm{loc}}(X,Y)\bigr|\le\rho_{\mathrm{loc}}(X)+\rho_{\mathrm{loc}}(Y)$.
\item $\rhoL(X)\le\rho_{\mathrm{loc}}(X)\le\bigl(\frac1n\sum_i(1-e^{-2\gamma\dist(x_i,\cL)^2})\bigr)^{1/2}$. In
particular, if all points of $X$ and $Y$ lie within $\varepsilon$ of $\cL$, then
$|\MMD(X,Y)-d_{\mathrm{loc}}(X,Y)|\le2\,\eta(\gamma\varepsilon^2)$, whatever the size of the sets $S(x)$.
\item $a(X)$ has at most $\sum_i|S(x_i)|$ non-zero entries. Computing it takes the landmarks near each observation and
blocks of $K$ of size $|S(x)|$; computing $d_{\mathrm{loc}}(X,Y)$ takes the entries of $K$ between the landmarks that
carry $a(X)$ and $a(Y)$. No $m\times m$ matrix is formed or factorised.
\item If $S(x)=\cL$ for all $x$, then $d_{\mathrm{loc}}=\dL$.
\end{enumerate}
\end{proposition}
\begin{proof}
By Lemma~\ref{lem:proj} for the landmark set $S$, $p_S(x)^2=1-k_S(x)^\top K_S^{-1}k_S(x)$. (i) $d_{\mathrm{loc}}$ is the
norm of a difference in $\cH$. Further $\norm{\mu_X-f_X}=\norm{\frac1n\sum_i(k_{x_i}-\Pi_{S(x_i)}k_{x_i})}\le
\frac1n\sum_ip_{S(x_i)}(x_i)\le\rho_{\mathrm{loc}}(X)$ by the triangle inequality and Jensen, and
$\bigl|\norm{\mu_X-\mu_Y}-\norm{f_X-f_Y}\bigr|\le\norm{\mu_X-f_X}+\norm{\mu_Y-f_Y}$. (ii) The span of $S(x)$ is contained
in $\cH_\cL$, which gives $p_{S(x)}(x)\ge\pL(x)$; the upper bound is Theorem~\ref{thm:apriori} for the landmark set
$S(x)$, whose nearest point to $x$ is at distance $\dist(x,\cL)$. (iii) holds by construction and (iv) by
Lemma~\ref{lem:proj}.
\end{proof}

The proposition says that the a priori guarantee of the cover (Corollary~\ref{cor:cover}, in its form for the distance)
needs one landmark per observation. Everything beyond the nearest landmark improves the typical error, not the
worst case. The representation $a(X)$ is a running mean of sparse vectors, so it is updated online and merged like
the AMRep embedding, and parts (a) to (c) of Theorem~\ref{thm:sampling} hold for $f_X$ in place of $s(X)$, because
$\norm{\Pi_{S(x)}k_x}\le1$. Two properties of AMRep are given up. The bound is two-sided: $d_{\mathrm{loc}}$ can exceed
MMD, for example for two single observations that are close to each other but have different nearest landmarks. And
the sparse vectors are compared through $K$ and not by a Euclidean distance; the Euclidean form
$\norm{K^{1/2}(a(X)-a(Y))}$ exists but is dense.

\begin{remark}[related coding schemes]\label{rem:coding}
With one landmark per observation, $f_X$ is a histogram of the sample over its nearest landmarks with kernel
weights. Restricting a soft assignment to the neighbourhood of an observation is known for sets of local image
descriptors as localized soft-assignment coding~\cite{liu2011defense}, and coefficients obtained from a
least-squares problem over the nearest codewords are those of the fast variant of locality-constrained linear
coding~\cite{wang2010llc}, there in the input space and here in the RKHS. What Proposition~\ref{prop:local}
adds is the bound against MMD.
\end{remark}

\begin{remark}[what truncation saves]\label{rem:cost}
Let $B$ be the number of landmarks kept per observation. The dense embedding stores $m$ numbers per sample and needs
the $m\times m$ factor $W$. Thresholding stores at most $nB$ numbers of $\tilde\varphi$ per sample and still needs $W$.
The local projection stores at most $nB$ coefficients and needs only the landmarks themselves, at the price of a
nearest-landmark search per observation. In both sparse variants the storage per sample is bounded by the sample and
not by the landmark set, so it stops growing when $m$ grows through the extent of the data. It does not shrink
below what the sample itself occupies: when every observation has its own landmarks, $nB\ge n$, and comparing two
samples through $K$ costs as much as the exact estimate. The saving comes from observations that share landmarks.
\end{remark}

\section{Measurements of the sparse variants}\label{sec:sparse-meas}

The variants are compared with the dense embedding and with random Fourier features of length $m$ on three
quantities: the number of non-zero entries stored per sample, the median of
$|\text{estimate}-\MMD^2|/\MMD^2$ over all pairs of a query and a database sample, and the share of queries whose
nearest database sample is the one that exact MMD returns.

\subsection{Data that extend over many kernel widths}

The synthetic data have intrinsic dimension $3$ in $\R^{30}$. Their extent grows with the number $C$ of classes at
constant density, so the landmark count grows in proportion while the neighbourhood of an observation stays the
same. Samples have $50$ points, $\gamma=1$ and $\gamma\varepsilon^2=1/2$.

\begin{table}[H]
\centering\small
\setlength{\tabcolsep}{4.5pt}
\begin{tabular}{@{}rr rr rrr rrr rr@{}}
\toprule
 & & \multicolumn{2}{c}{dense} & \multicolumn{3}{c}{threshold $\tau=0.01$} & \multicolumn{3}{c}{local, $b=16$} &
\multicolumn{2}{c}{RFF, $D=m$}\\
$C$ & $m$ & error & same NN & nnz & error & same NN & nnz & error & same NN & error & same NN\\
\midrule
6 & 296 & 0.026 & 0.883 & 128 & 0.025 & 0.883 & 91 & 0.026 & 0.883 & 0.051 & 0.817\\
12 & 555 & 0.024 & 0.933 & 120 & 0.024 & 0.933 & 88 & 0.026 & 0.875 & 0.040 & 0.850\\
24 & 1207 & 0.021 & 0.938 & 144 & 0.022 & 0.938 & 100 & 0.023 & 0.879 & 0.027 & 0.867\\
48 & 2324 & 0.020 & 0.902 & 178 & 0.020 & 0.902 & 108 & 0.021 & 0.873 & 0.019 & 0.898\\
\bottomrule
\end{tabular}
\caption{Growing extent at fixed resolution. nnz: mean number of non-zero entries stored per sample; the dense
embedding and the random features store $m$ numbers. Error: median of $|\text{estimate}-\MMD^2|/\MMD^2$.}\label{tab:extent}
\end{table}

While the landmark count grows almost eightfold, the thresholded vector keeps $120$ to $178$ non-zero entries and the
local projection $88$ to $108$. Thresholding at $\tau=0.01$ changes the error by at most $0.001$ and leaves the share
of queries that agree with exact MMD unchanged. This is the case in which the assumption behind truncation holds in full: the landmark set is large
because the data are spread out, each sample touches a small part of it, and the cost per sample follows the sample
and not the landmark set. Random features of equal length catch up as $m$ grows, because their error falls with
their length while that of AMRep is fixed by $\gamma\varepsilon^2$.

Table~\ref{tab:resolution} varies the resolution and the amount of truncation for $C=12$.

\begin{table}[H]
\centering\small
\setlength{\tabcolsep}{3.5pt}
\begin{tabular}{@{}l rrr rrr rrr@{}}
\toprule
 & \multicolumn{3}{c}{$\gamma\varepsilon^2=1$, $m=262$} & \multicolumn{3}{c}{$\gamma\varepsilon^2=1/2$, $m=555$} &
\multicolumn{3}{c}{$\gamma\varepsilon^2=1/4$, $m=1151$}\\
 & \multicolumn{3}{c}{$\lambda_{\min}(K)=0.32$} & \multicolumn{3}{c}{$\lambda_{\min}(K)=0.067$} &
\multicolumn{3}{c}{$\lambda_{\min}(K)=0.013$}\\
variant & nnz & error & same NN & nnz & error & same NN & nnz & error & same NN\\
\midrule
dense & 262 & 0.093 & 0.733 & 555 & 0.024 & 0.933 & 1151 & 0.006 & 0.983\\
threshold $\tau=0.1$ & 37 & 0.112 & 0.750 & 79 & 0.029 & 0.792 & 173 & 0.028 & 0.725\\
threshold $\tau=0.01$ & 56 & 0.093 & 0.733 & 120 & 0.024 & 0.933 & 254 & 0.006 & 0.983\\
threshold $\tau=0.001$ & 73 & 0.093 & 0.733 & 156 & 0.024 & 0.933 & 331 & 0.006 & 0.983\\
local $b=1$ & 16 & 0.469 & 0.367 & 23 & 0.365 & 0.383 & 32 & 0.230 & 0.425\\
local $b=4$ & 31 & 0.065 & 0.650 & 47 & 0.036 & 0.742 & 73 & 0.046 & 0.800\\
local $b=16$ & 69 & 0.092 & 0.742 & 88 & 0.026 & 0.875 & 129 & 0.006 & 0.933\\
RFF, $D=m$ & 262 & 0.052 & 0.758 & 554 & 0.040 & 0.850 & 1150 & 0.023 & 0.900\\
\bottomrule
\end{tabular}
\caption{Resolution of the cover and amount of truncation, synthetic data with $C=12$; columns as in Table~\ref{tab:extent}.}\label{tab:resolution}
\end{table}

A threshold of $0.01$ is harmless at all three resolutions and removes about four fifths of the entries. A threshold
of $0.1$ is too coarse, and it hurts most at the finest cover, where $\lambda_{\min}(K)$ is smallest, as
Proposition~\ref{prop:threshold} predicts. The bound of that proposition names the right quantity but is far too
large to choose $\tau$ by: at $\tau=0.01$ it evaluates to $0.57$, $1.82$ and $6.02$ for the three covers, while the
observed change of the error is below $0.001$. The local projection needs about $16$ landmarks per observation to
match the error of the dense embedding in three intrinsic dimensions, and its agreement with exact MMD on the
nearest neighbour then stays up to six points lower. With one landmark it keeps its guarantee
(Proposition~\ref{prop:local}(ii)), but its squared distance deviates from the squared MMD by $23$ to $47\%$ in the
median.

\subsection{A real example in 18 dimensions}

The handwritten digits bundled with scikit-learn are $1{,}797$ images of $8\times8$ pixels. Each image is turned
into a sample of $25$ observations, its $4\times4$ patches together with their position, which gives $d=18$; this is
the setting of sets of local descriptors~\cite{bo2009emk}. There are $1{,}000$ database and $500$ query samples, and
a query receives the label of its nearest database sample. Two kernel widths are used: $\gamma_0=0.194$, the
reciprocal of the median squared distance between patches, and $4\gamma_0$. With exact MMD the accuracy is $0.966$
at $\gamma_0$, $0.994$ at $4\gamma_0$ and $0.978$ at $16\gamma_0$, so the narrower kernel $4\gamma_0$ is the better
operating point for the task. The greedy cover of the $25{,}000$ database patches has $640$, $3{,}331$, $9{,}724$
and $17{,}305$ landmarks at $\gamma_0\varepsilon^2=1/4$, $1/8$, $1/16$ and $1/32$; the first two sets are used.

\begin{table}[H]
\centering\small
\setlength{\tabcolsep}{4.5pt}
\begin{tabular}{@{}l rrrr rrrr@{}}
\toprule
 & \multicolumn{4}{c}{$m=640$} & \multicolumn{4}{c}{$m=3331$}\\
variant & nnz & error & same NN & accuracy & nnz & error & same NN & accuracy\\
\midrule
\multicolumn{9}{@{}l}{$\gamma=\gamma_0$: \ $\gamma\varepsilon^2=1/4$ and $1/8$, \ $\lambda_{\min}(K)=7.8\cdot10^{-3}$ and
$3.9\cdot10^{-4}$, \ exact MMD accuracy $0.966$}\\[2pt]
dense & 640 & 0.031 & 0.946 & 0.966 & 3331 & 0.003 & 0.994 & 0.966\\
threshold $\tau=0.1$ & 640 & 0.056 & 0.740 & 0.970 & 3331 & 5.52 & 0.232 & 0.854\\
threshold $\tau=0.01$ & 640 & 0.031 & 0.946 & 0.966 & 3331 & 0.003 & 0.994 & 0.966\\
local $b=1$ & 23 & 0.246 & 0.290 & 0.970 & 24 & 0.160 & 0.386 & 0.972\\
local $b=4$ & 81 & 0.265 & 0.572 & 0.978 & 94 & 0.150 & 0.594 & 0.976\\
local $b=16$ & 243 & 0.210 & 0.766 & 0.974 & 338 & 0.089 & 0.792 & 0.976\\
RFF, $D=m$ & 640 & 0.047 & 0.902 & 0.968 & 3330 & 0.026 & 0.952 & 0.968\\
\midrule
\multicolumn{9}{@{}l}{$\gamma=4\gamma_0$: \ $\gamma\varepsilon^2=1$ and $1/2$, \ $\lambda_{\min}(K)=0.25$ and $0.046$, \
exact MMD accuracy $0.994$}\\[2pt]
dense & 640 & 0.337 & 0.800 & 0.988 & 3331 & 0.097 & 0.914 & 0.992\\
threshold $\tau=0.1$ & 521 & 0.182 & 0.774 & 0.984 & 2818 & 3.82 & 0.628 & 0.980\\
threshold $\tau=0.01$ & 640 & 0.330 & 0.804 & 0.990 & 3331 & 0.038 & 0.916 & 0.992\\
local $b=1$ & 23 & 0.621 & 0.406 & 0.976 & 24 & 0.409 & 0.476 & 0.984\\
local $b=4$ & 81 & 0.452 & 0.654 & 0.980 & 94 & 0.232 & 0.702 & 0.986\\
local $b=16$ & 243 & 0.414 & 0.756 & 0.982 & 338 & 0.177 & 0.806 & 0.988\\
RFF, $D=m$ & 640 & 0.035 & 0.868 & 0.990 & 3330 & 0.015 & 0.936 & 0.992\\
\bottomrule
\end{tabular}
\caption{Digit patches, $d=18$, samples of $25$ observations; nnz, error and same NN as in
Table~\ref{tab:extent}. Accuracy: 1-NN accuracy on $500$ queries, whose
standard error is between $0.004$ and $0.008$.}\label{tab:digits}
\end{table}

Four observations follow from Table~\ref{tab:digits}.
\begin{itemize}[leftmargin=*]
\item \textbf{The dense embedding works in 18 dimensions when the kernel is wide.} At $\gamma_0$, $640$ landmarks
reproduce the squared MMD to $3\%$ and $3{,}331$ landmarks to $0.3\%$, with the same nearest neighbour as exact MMD
for $94.6\%$ and $99.4\%$ of the queries. Random features of the same length reach $4.7\%$ and $2.6\%$. Between
the first two covers the landmark count grows by a factor of $5.2$ for a factor of $\sqrt2$ in $\varepsilon$, which
is the growth of a set of dimension about five, not eighteen.
\item \textbf{At the kernel width that classifies best, the same landmark sets are too coarse.} At $4\gamma_0$ they
correspond to $\gamma\varepsilon^2=1$ and $1/2$, the certificate rises to $\rho=0.59$ and $0.34$, the loss to $34\%$ and
$10\%$, and random features of the same length are closer to MMD. Reaching $\gamma\varepsilon^2=1/4$ would take the
$9{,}724$ landmarks of the third cover. The certificate reports this without reference to exact MMD.
\item \textbf{Thresholding gives no sparsity here.} A sample of patches covers the whole range of the data, so at a
safe threshold every landmark keeps a non-zero entry, and a threshold of $0.1$ produces errors of several hundred
per cent on the finer cover, where $\lambda_{\min}(K)$ is small.
\item \textbf{The local projection is sparse and classifies as well, but it no longer measures MMD.} With $23$ to
$338$ coefficients in place of $640$ to $3{,}331$ numbers, its 1-NN accuracy is between $0.970$ and $0.988$: not
below exact MMD at $\gamma_0$ and up to $0.018$ below it at $4\gamma_0$. Its squared distance deviates from the
squared MMD by $9$ to $62\%$.
\end{itemize}
In all rows but one the 1-NN accuracy stays within $0.02$ of exact MMD; the exception is the unstable threshold. The
task is thus much less sensitive to the approximation than the distance itself.

\section{What this chapter establishes}\label{sec:dim-practice}

\begin{itemize}[leftmargin=*]
\item \textbf{What a cover costs.} Its size is governed by the intrinsic dimension of the data and by their extent in
kernel widths, not by the number of coordinates, and it never exceeds the number of training points
(Proposition~\ref{prop:coversize}, Table~\ref{tab:coversize}). Where the data are full-dimensional at the scale of
the kernel, a cover of a useful radius takes almost every training point as a landmark.
\item \textbf{The size of a cover is not a measure of accuracy.} It says what the guarantee of
Corollary~\ref{cor:cover} costs. A landmark set far smaller than a cover can approximate MMD well, and how well is
read off the certificate: in Table~\ref{tab:budget} the loss follows $\rho$, not the dimension as such.
\item \textbf{A landmark budget on full-dimensional data loses accuracy gradually, and the certificate marks the
point where random features take over.} In the rows of Table~\ref{tab:budget} with $\rho$ up to $0.28$, AMRep is
closer to MMD than random features of the same length; from $\rho=0.31$ on it is farther. Its distance remains a
lower bound on MMD with a valid certificate throughout.
\item \textbf{Truncation pays where the data spread over many kernel widths, and only there.} Each sample then
touches a small part of the landmark set, and thresholding at $\tau=0.01$ or the local projection keeps the storage
per sample at the size dictated by the sample (Table~\ref{tab:extent}). The threshold has to respect the
conditioning of $K$: $\tau=0.01$ was safe on these data and $\tau=0.1$ was not (Tables~\ref{tab:resolution}
and~\ref{tab:digits}). The local projection needs no global matrix and keeps the a priori bound of the cover, but its
error is two-sided and it needed about $16$ landmarks per observation to match the dense embedding. Where a sample
covers the whole range of the data, as a set of image patches does, there is nothing to truncate
(Table~\ref{tab:digits}), and a landmark set that is large because the data are full-dimensional cannot be truncated
away either: the number of landmarks that an observation needs around it is itself exponential in the intrinsic
dimension (Proposition~\ref{prop:reach}).
\item \textbf{The kernel width decides which case applies.} The same landmarks on the same data gave an accurate
approximation at $\gamma_0$ and a coarse one at $4\gamma_0$ (Table~\ref{tab:digits}). The kernel width is chosen for
the task; the landmark count that the data then require follows from it.
\item \textbf{Classification was less sensitive than the distance.} The 1-NN accuracy stayed within $0.02$ of exact
MMD in all rows but one of Tables~\ref{tab:budget} and~\ref{tab:digits}, also where the distance was far from MMD.
This is an observation on easy tasks and not a property of the method.
\end{itemize}
These findings rest on synthetic data and one real data set. Chapter~\ref{ch:comparison} repeats the measurements on
thirteen real data sets, and Chapter~\ref{ch:conclusions} draws the conclusions for the use of the method.

\chapter{Comparison on real data}\label{ch:comparison}

On thirteen real data sets the certificate of Theorem~\ref{thm:cert} told the cases in which AMRep approximates MMD
well from those in which it does not, and the size of a cover did not. A mean certificate of at most $0.15$, the
threshold fixed before the comparison, went with an error below $5\%$ in all $122$ cases with cover landmarks and
in all $141$ with $k$-means landmarks, and in every one of them AMRep was closer to MMD than random Fourier
features of the same length. Above a certificate of $0.3$ random features were closer in $190$ of $197$ cases. The
rule taken from the synthetic experiments, a cover of radius $\gamma\varepsilon^2=1/4$ within $4{,}096$ landmarks,
named the more accurate method in $39$ of $65$ splits. Landmarks placed by $k$-means needed fewer
landmarks than a cover for the same accuracy, and with them AMRep was closer to MMD than random features on eleven
of the thirteen data sets.
Chapter~\ref{ch:conclusions} draws the conclusions.

\section{Question and protocol}\label{sec:cmp-protocol}

The synthetic experiments of Chapters~\ref{ch:validation} and~\ref{ch:dimension} suggest two ways of telling in
advance whether AMRep will approximate MMD well on given data. The first looks at the landmarks: a cover of radius
$\gamma\varepsilon^2=1/4$, at which those experiments reached an error of about $1\%$, should be affordable at the
kernel width of the task. The second looks at the samples: their certificate should be small. This chapter fixes
both as rules before any comparison is run and tests them on thirteen public data sets, against the other ways of
giving each sample one vector. It also measures the two things that an embedding with landmarks presupposes: that
it is cheaper than exact MMD once many samples are compared, and that the landmarks come from data that represent
the samples to come.

\paragraph{Data.}
The data sets are those whose objects are sets of observations and that ship inside three Python packages
(scikit-learn, sktime 1.3.0 and mil 1.0.5), so that the comparison can be repeated without further downloads; the
script \texttt{experiments/get\_data.py} unpacks them. Table~\ref{tab:realdata} lists them. The series are part of the UCR
and UEA time series archives~\cite{dau2019ucr,bagnall2018uea}; among the multiple-instance sets, the two Musk sets go
back to~\cite{dietterich1997mil} and the bird-song recordings to~\cite{briggs2012birds}. Four are univariate series, each
turned into the set of its pairs of consecutive values after thinning to at most $150$ points; two are multivariate
series, whose observations are the readings at single time points; six are benchmark sets of multiple-instance
learning, whose samples are bags of feature vectors; the last is the set of digit patches of
Section~\ref{sec:sparse-meas}. Every feature is standardised once per data set. None of the sets is network traffic.

\begin{table}[H]
\centering\small
\setlength{\tabcolsep}{4.5pt}
\begin{tabular}{@{}llrrrrrr@{}}
\toprule
data set & observations & samples & classes & $d$ & size & $\gamma/\gamma_0$ & exact MMD\\
\midrule
ItalyPower & electricity demand curves & 1096 & 2 & 2 & 23 & 16 (4/5) & 0.915\\
GunPoint & hand trajectories & 200 & 2 & 2 & 149 & 4 (3/5) & 0.876\\
OSULeaf & leaf outlines & 442 & 6 & 2 & 149 & 16 & 0.560\\
PLAID & appliance current signatures & 1074 & 11 & 2 & 149 & 16 (3/5) & 0.578\\
BasicMotions & motion sensor readings & 80 & 4 & 6 & 100 & 0.25 & 1.000\\
CorelDogs & image segments & 2000 & 2 & 9 & 3 & 4 (4/5) & 0.686\\
Protein & protein sequence windows & 193 & 2 & 9 & 145 & 4 (4/5) & 0.577\\
JapaneseVowels & speech frames & 640 & 9 & 12 & 15 & 4 & 0.970\\
DigitPatches & patches of digit images & 1797 & 10 & 18 & 25 & 4 (3/5) & 0.987\\
Birds & audio segments & 548 & 2 & 38 & 17 & 0.25 (4/5) & 0.940\\
Musk1 & molecule conformations & 92 & 2 & 166 & 4 & 0.25 (2/5) & 0.787\\
Musk2 & molecule conformations & 102 & 2 & 166 & 12 & 1 (3/5) & 0.769\\
Elephant & image segments & 200 & 2 & 230 & 7 & 0.25 & 0.776\\
\bottomrule

\end{tabular}
\caption{The thirteen data sets. Size: median number of observations per sample. $\gamma/\gamma_0$: kernel width
chosen most often over the five splits (with its count where the splits disagree). Exact MMD: balanced 1-NN accuracy
of the plain MMD estimate, mean over the splits.}\label{tab:realdata}
\end{table}

\paragraph{Splits and kernel width.}
The samples of each data set are split five times at random, within classes, into two thirds that form the database
and one third that are the queries. The kernel width is chosen for the task and not for the method:
$\gamma_0$ is the reciprocal of the median squared distance between $2{,}000$ random observations, and for every
split $\gamma\in\gamma_0\cdot\{\tfrac14,1,4,16\}$ is the value with the best leave-one-out balanced accuracy of a
1-NN classifier with exact MMD on the database samples. All methods then use this $\gamma$, and landmarks and
frequencies are built from the database observations only.

\paragraph{Two rules, fixed in advance.}
For every split the greedy cover of the database observations at $\gamma\varepsilon^2=1/4$ is built. The
\emph{size rule} gives the verdict \emph{AMRep} if that cover has at most $4{,}096$ landmarks and \emph{random
features} otherwise. The \emph{certificate rule} accepts an embedding if the mean certificate of the query samples
is at most $0.15$, with the claim that the median relative error of the squared distance is then at most $5\%$. The
verdicts of the size rule were written to a file before the comparisons of Section~\ref{sec:cmp-rule} were run.

\paragraph{Methods.}
All methods give every sample one vector of length $m$ and compare two samples by the Euclidean distance.
\begin{itemize}[leftmargin=*]
\item \textbf{AMRep with cover landmarks}: a farthest-point cover of exactly $m$ landmarks, for
$m\in\{64,256,1024,4096\}$ as far as the database has that many distinct observations, and the greedy cover at
$\gamma\varepsilon^2=1/4$ where the verdict of the size rule is AMRep. Where a table says AMRep without naming the
landmarks, it is this.
\item \textbf{AMRep with other landmarks}: the same embedding with $m$ landmarks drawn uniformly from the database
observations, which is the Nystr\"om mean embedding of~\cite{chatalic2022nystrom} with one landmark set for all
samples, and with the centres of a $k$-means clustering, a stand-in for the learned landmarks
of~\cite{bo2009emk}.
\item \textbf{Random Fourier features} (RFF) of length $m$~\cite{zhao2015fastmmd}.
\item \textbf{The cover vector} $\varphi$ without the whitening step, the ablation of Section~\ref{sec:val-knn}.
\item \textbf{The sparse variants} of Section~\ref{sec:sparse}: thresholding at $\tau=0.01$ and the local projection
with $b=16$.
\end{itemize}
The reference is the plain estimate of MMD between all pairs of a query and a database sample.

\paragraph{Measures.}
The \emph{error} of a method is the median, over those pairs, of $|\text{estimate}-\MMD^2|/\MMD^2$. Its
\emph{same-neighbour share} is the share of queries whose nearest database sample is the one that exact MMD
returns. Accuracy is the balanced accuracy of the 1-NN classifier. The certificate $\rho$ and the bound of
Theorem~\ref{thm:cert} are evaluated on $40$ query and $40$ database samples per split and landmark set, for
all three kinds of landmarks. All
numbers are means over the five splits unless stated otherwise, and are produced by
\texttt{experiments/exp7\_real\_data.py}; the tables are written by \texttt{exp7\_report.py} and the figures by
\texttt{exp7\_figures.py}.

\section{The size of a cover as a criterion}\label{sec:cmp-rule}

The verdict of the size rule is AMRep for eleven data sets and random features for two, DigitPatches and PLAID,
whose covers at $\gamma\varepsilon^2=1/4$ exceed $4{,}096$ landmarks in all five splits. Table~\ref{tab:rule} compares
the two methods at the length the rule looks at: the size of that cover where the verdict is AMRep, and $4{,}096$ otherwise.

\begin{table}[H]
\centering\small
\setlength{\tabcolsep}{3.8pt}
\begin{tabular}{@{}lrlrr rr rr rr r@{}}
\toprule
 & & & & & \multicolumn{2}{c}{error} & \multicolumn{2}{c}{same neighbour} & \multicolumn{2}{c}{accuracy} & \\
data set & cover & verdict & $m$ & $\rho$ & AMRep & RFF & AMRep & RFF & AMRep & RFF & hits\\
\midrule
ItalyPower & 251 & AMRep & 251 & 0.04 & 0.0020 & 0.078 & 0.99 & 0.67 & 0.92 & 0.90 & 5/5\\
GunPoint & 26 & AMRep & 26 & 0.08 & 0.011 & 0.35 & 0.98 & 0.72 & 0.87 & 0.86 & 5/5\\
OSULeaf & 196 & AMRep & 196 & 0.04 & 0.0014 & 0.081 & 1.00 & 0.75 & 0.56 & 0.55 & 5/5\\
PLAID & $>$4096 & RFF & 4096 & 0.24 & 0.078 & 0.015 & 0.88 & 0.96 & 0.58 & 0.58 & 3/5\\
BasicMotions & 161 & AMRep & 161 & 0.08 & 0.010 & 0.076 & 1.00 & 0.88 & 1.00 & 1.00 & 5/5\\
CorelDogs & 1316 & AMRep & 1316 & 0.14 & 0.017 & 0.031 & 0.96 & 0.84 & 0.68 & 0.69 & 5/5\\
Protein & 2292 & AMRep & 2292 & 0.24 & 0.034 & 0.046 & 0.96 & 0.80 & 0.58 & 0.56 & 3/5\\
JapaneseVowels & 2483 & AMRep & 2483 & 0.27 & 0.024 & 0.018 & 0.98 & 0.90 & 0.97 & 0.97 & 0/5\\
DigitPatches & $>$4096 & RFF & 4096 & 0.55 & 0.34 & 0.015 & 0.79 & 0.92 & 0.98 & 0.99 & 5/5\\
Birds & 34 & AMRep & 34 & 0.22 & 0.14 & 0.14 & 0.77 & 0.40 & 0.94 & 0.92 & 3/5\\
Musk1 & 113 & AMRep & 113 & 0.53 & 0.38 & 0.22 & 0.74 & 0.54 & 0.77 & 0.80 & 0/5\\
Musk2 & 111 & AMRep & 111 & 0.37 & 0.31 & 0.22 & 0.75 & 0.65 & 0.69 & 0.69 & 0/5\\
Elephant & 131 & AMRep & 131 & 0.36 & 0.30 & 0.093 & 0.74 & 0.65 & 0.78 & 0.75 & 0/5\\
\bottomrule

\end{tabular}
\caption{The size rule and its outcome. Cover: size of the greedy cover at $\gamma\varepsilon^2=1/4$, median over the
splits. $m$: length at which the methods are compared; AMRep uses that cover, or the farthest-point cover with
$4{,}096$ landmarks where the verdict is random features (RFF). $\rho$: certificate of the query samples. Hits: splits
in which the method named by the verdict has the smaller error.}\label{tab:rule}
\end{table}

\paragraph{By the error.}
The size rule names the method with the smaller error in $39$ of the $65$ splits. It is right in all five splits for six
data sets and wrong in all five for four. Where it is right, the margin is wide: on the three series sets with
verdict AMRep the error of AMRep is $0.14$ to $1.1\%$ against $7.8$ to $35\%$ for random features of the same
length, and on BasicMotions $1.0\%$ against $7.6\%$. Where it is wrong, the cover was affordable for a reason that
has nothing to do with accuracy. On Musk1, Musk2 and Elephant, with $166$ and $230$ dimensions, the kernel chosen
for the task is wide and the database small, so that a cover of $111$ to $131$ landmarks exists, but the queries
lie far from it: $\rho$ is $0.36$ to $0.53$ and AMRep loses $30$ to $38\%$ of the squared MMD, against an error of
$9$ to $22\%$ for random features. On JapaneseVowels the two are close ($2.4\%$ against $1.8\%$).

\paragraph{By the nearest neighbour.}
Judged by the share of queries that receive the neighbour of exact MMD, the size rule is right in $63$ of $65$
splits: AMRep is ahead of random features on all eleven data sets with verdict AMRep, including the four on which
its error is larger, and behind on the two with verdict random features. This repeats the observation of
Section~\ref{sec:budget} that the one-sided error of the projection disturbs the order of the distances less than
the two-sided error of random features does; it remains an observation.

\paragraph{By the accuracy.}
The balanced accuracy of the 1-NN classifier hardly separates the methods. With AMRep it is within $0.013$ of
exact MMD on twelve data sets and with random features within $0.024$; on Musk2, with $34$ queries per split, both
lose $0.08$.

\paragraph{The whitening step.}
Without whitening, the vector of mean kernel values returns the neighbour of exact MMD for $27$ to $84\%$ of the
queries, against $74$ to $100\%$ for AMRep, and for fewer than AMRep on every data set. Its distance is not an
estimate of MMD, so it has no error in the sense used here. Its accuracy is within $0.055$ of exact MMD in either
direction ($0.048$ above on Protein, $0.055$ below on Elephant).

\begin{figure}[H]
\centering
\includegraphics[width=\textwidth]{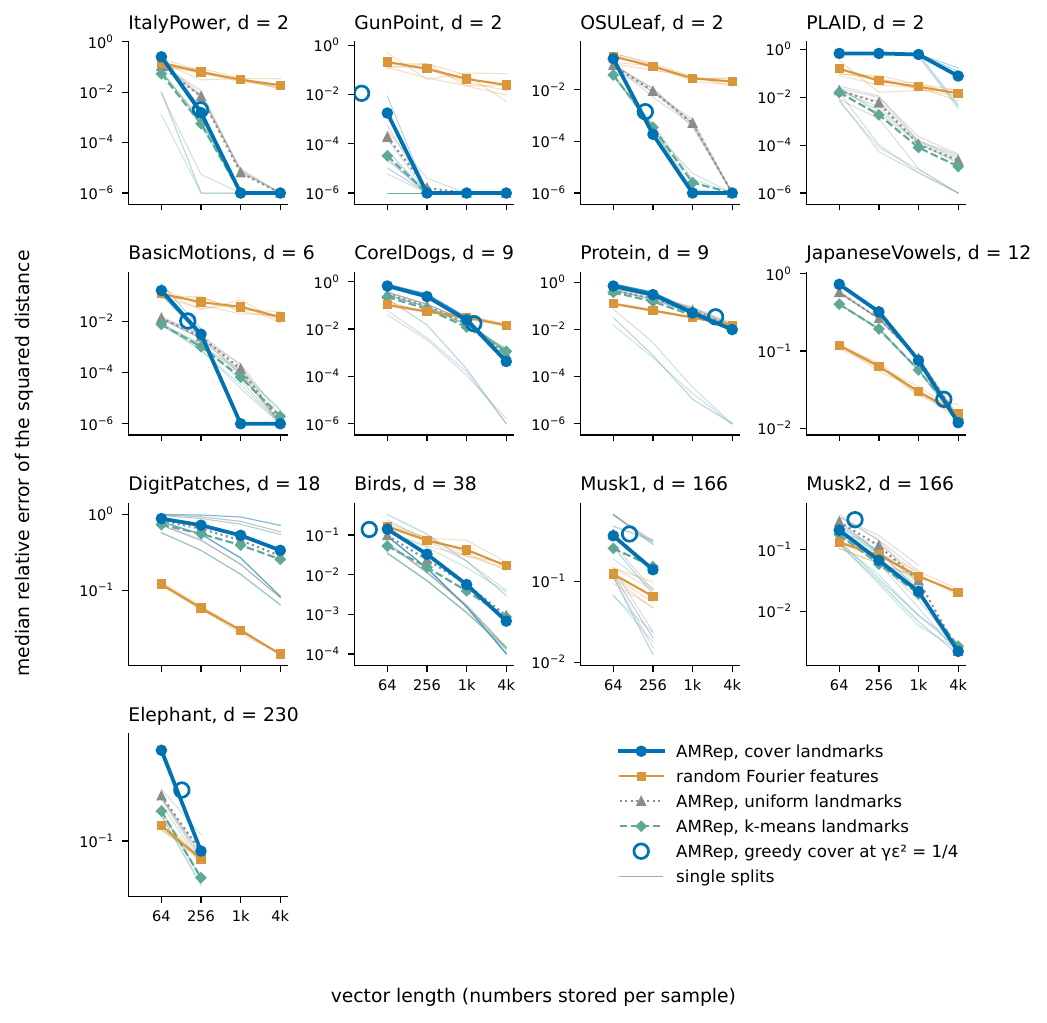}
\caption{Error against vector length on the thirteen data sets, in order of dimension. Thick lines: mean of five
splits; thin lines: single splits, whose kernel widths can differ. Errors below $10^{-6}$ are drawn at $10^{-6}$.
The lengths are $64$, $256$, $1{,}024$ and $4{,}096$; Musk1 and Elephant have fewer than $1{,}024$ distinct
database observations.}\label{fig:lengths}
\end{figure}

\paragraph{By the length.}
Figure~\ref{fig:lengths} shows the comparison at fixed lengths, where AMRep uses a farthest-point cover. On
ItalyPower, GunPoint, OSULeaf and BasicMotions its error falls below $0.4\%$ at $256$ landmarks and below
$10^{-4}$ at $1{,}024$, while the error of random features decays with the square root of the length and is still
$1.5$ to $2.5\%$ at $4{,}096$. On CorelDogs, Protein and JapaneseVowels, with $9$ to $12$ dimensions, random
features are ahead at the short lengths, up to $256$ on CorelDogs and up to $1{,}024$ on the other two, and AMRep
is ahead at $4{,}096$ ($0.04\%$, $1.0\%$ and $1.2\%$ against about $1.5\%$). On DigitPatches random features are ahead at every length. PLAID is the exception among the
low-dimensional sets and is taken up in Section~\ref{sec:cmp-landmarks}.

The four data sets of more than thirty dimensions do not line up by their dimension. On Birds the farthest-point
cover is ahead of random features at every length, with $\rho=0.12$ and an error of $3.3\%$ at $256$ landmarks and
of $0.6\%$ at $1{,}024$; on Musk2 it is ahead from $256$ landmarks on. For these two the cover at
$\gamma\varepsilon^2=1/4$ was too coarse, and a finer one within the same budget would have served. On Musk2 the
$1{,}024$ landmarks are between a fifth and two fifths of the database observations, so the database samples are
represented almost exactly and the error is that of the queries. On Musk1 and Elephant, whose databases hold fewer
than a thousand observations, random features are ahead at both lengths available.

\section{Choice of landmarks}\label{sec:cmp-landmarks}

The cover, a uniform sample of the database observations and $k$-means centres all feed the same embedding, so
Theorems~\ref{thm:exact} and~\ref{thm:cert} apply to all three. Table~\ref{tab:worst} compares them at the length
of Table~\ref{tab:rule}, and Figure~\ref{fig:lengths} at the fixed lengths.

\begin{table}[H]
\centering\small
\begin{tabular}{@{}lr rr rr rr@{}}
\toprule
 & & \multicolumn{2}{c}{cover} & \multicolumn{2}{c}{uniform sample} & \multicolumn{2}{c}{$k$-means}\\
data set & $m$ & median & worst 5\% & median & worst 5\% & median & worst 5\%\\
\midrule
ItalyPower & 251 & 0.0020 & 0.0035 & 0.011 & 0.032 & 0.00065 & 0.0093\\
GunPoint & 26 & 0.011 & 0.023 & 0.072 & 0.097 & 0.00010 & 0.0015\\
OSULeaf & 196 & 0.0014 & 0.0022 & 0.013 & 0.027 & 0.00091 & 0.0069\\
PLAID & 4096 & 0.078 & 0.32 & 0.000022 & 0.028 & 0.000013 & 0.025\\
BasicMotions & 161 & 0.010 & 0.015 & 0.0047 & 0.016 & 0.0023 & 0.011\\
CorelDogs & 1316 & 0.017 & 0.045 & 0.013 & 0.063 & 0.0088 & 0.044\\
Protein & 2292 & 0.034 & 0.094 & 0.042 & 0.12 & 0.027 & 0.084\\
JapaneseVowels & 2483 & 0.024 & 0.072 & 0.028 & 0.087 & 0.021 & 0.077\\
DigitPatches & 4096 & 0.34 & 0.37 & 0.29 & 0.34 & 0.26 & 0.31\\
Birds & 34 & 0.14 & 0.21 & 0.10 & 0.16 & 0.058 & 0.094\\
Musk1 & 113 & 0.38 & 0.56 & 0.40 & 0.57 & 0.31 & 0.48\\
Musk2 & 111 & 0.31 & 0.41 & 0.39 & 0.52 & 0.28 & 0.40\\
Elephant & 131 & 0.30 & 0.43 & 0.16 & 0.41 & 0.096 & 0.33\\
\bottomrule

\end{tabular}
\caption{Error of AMRep for three ways of choosing the landmarks. Median: the error as defined in
Section~\ref{sec:cmp-protocol}. Worst 5\%: 95th percentile, over the query samples, of the median relative error
of a query's distances.}\label{tab:worst}
\end{table}

\noindent At these landmark sets, $k$-means landmarks give the smallest median error on all thirteen data sets,
and the smallest error for the worst $5\%$ of the queries on ten; the cover is better in that tail on ItalyPower,
OSULeaf and JapaneseVowels. The bound of the cover, which holds for every covered sample in advance, therefore
does not show as a smaller error, not even for the samples that are approximated worst. None of these tasks,
however, consists of rare samples, the case for which~\cite{kohout2018amrep} chose the cover.

The advantage of $k$-means landmarks depends on their number (Figure~\ref{fig:lengths}). With $64$ landmarks they
are more accurate than a farthest-point cover on all thirteen data sets, with $256$ on ten, with $1{,}024$ on seven
of eleven and with $4{,}096$ on two of eleven. Where the cover is at least as accurate, its landmarks are a large
share of the database observations, and it is ahead by at most $0.12$ percentage points of error, except on Musk1
at $256$ landmarks ($1.3$ points). The two data sets on which $k$-means landmarks stay ahead at $4{,}096$ are
DigitPatches and PLAID, both by about $8$ points. $k$-means landmarks thus reach a given accuracy with fewer
landmarks, and with landmarks as numerous as the training observations the construction no longer matters.

\begin{figure}[H]
\centering
\includegraphics[width=4.3in]{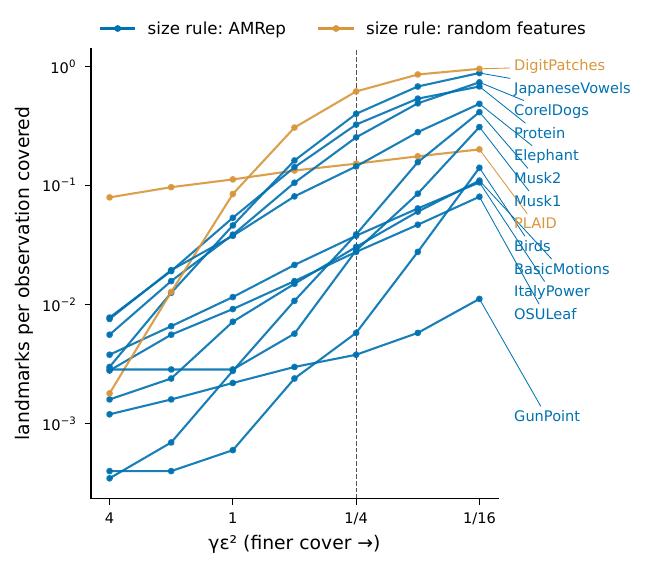}
\caption{Size of the greedy cover, relative to the number of observations it covers, as the radius shrinks (first
split, at most $5{,}000$ database observations, kernel width of that split). Colour: verdict of the size rule. The
dashed line marks $\gamma\varepsilon^2=1/4$. A value of one means that every observation is its own landmark.}\label{fig:covers}
\end{figure}

PLAID shows what a cover pays for. Its kernel is narrow: the width $1/\sqrt\gamma$ chosen for the task is $0.023$
standard deviations of a coordinate, while single observations lie up to $14.8$ standard deviations from the
centre. The data thus spread over more than six hundred kernel widths, against at most $48$ for the other twelve
data sets. A cover places its landmarks by the volume that the data occupy, $k$-means by their mass. Of the
$1{,}024$ landmarks of a farthest-point cover, $66\%$ lie beyond three standard deviations, where $3.6\%$ of the
observations are; the covering radius is still $\gamma\varepsilon^2=18$, and the error is $62\%$. $1{,}024$ landmarks
drawn uniformly or placed by $k$-means reach an error of $10^{-4}$. Figure~\ref{fig:covers} shows the same from the
side of the size rule: the cover of PLAID holds $8\%$ of the observations already at $\gamma\varepsilon^2=4$.

\section{The certificate as a criterion}\label{sec:cmp-cert}

\begin{figure}[H]
\centering
\includegraphics[width=\textwidth]{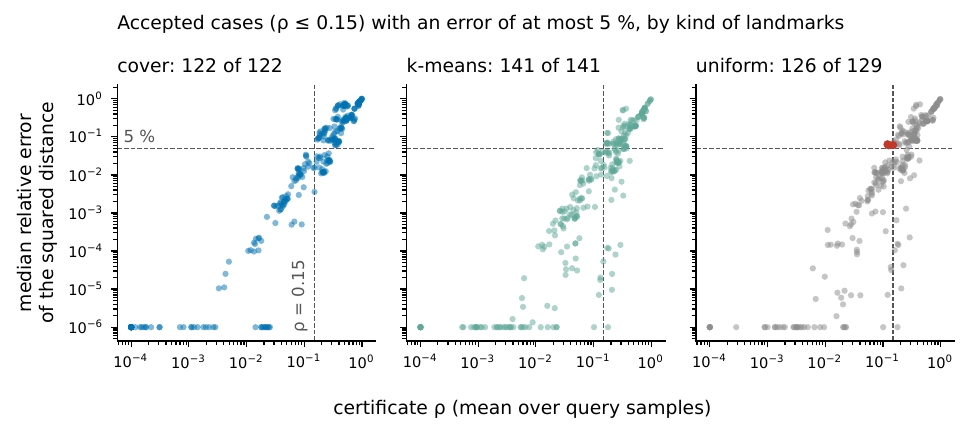}
\caption{Certificate against observed error of AMRep for three choices of landmarks, one point per data set, split
and landmark set ($292$ points per panel). Dashed lines: the certificate rule. Red: accepted cases with an error
above $5\%$. Certificates below $10^{-4}$ and errors below $10^{-6}$ are drawn at these values.}\label{fig:certificate}
\end{figure}

Figure~\ref{fig:certificate} plots the certificate against the error for every combination of a data set, a split
and a landmark set, $292$ for each of the three kinds of landmarks.

\paragraph{The certificate rule.}
With cover landmarks the rule held without exception: $\rho\le0.15$ in $122$ cases, and in all of them the error is
below $5\%$, the largest being $3.4\%$. With $k$-means landmarks, whose certificates were computed after the
comparison and held against the same rule, it held in all $141$ accepted cases, the largest error being $4.5\%$.
With landmarks drawn uniformly the error exceeded $5\%$ in $3$ of $129$ accepted cases and reached $6.3\%$.

The rule is sufficient and not necessary. Of the $170$ cases with cover landmarks and $\rho>0.15$, $30$ also have
an error below $5\%$. With $k$-means landmarks PLAID is approximated to better than $0.1\%$ from $1{,}024$
landmarks on, while its certificate stays at $0.15$ to $0.20$. The certificate adds up what every observation
loses under the projection, and on PLAID a few observations of each sample lie far from all landmarks. Their
losses hardly change the distance between two samples, because the lost parts of different observations are not
aligned (Remark~\ref{rem:rates}).

The statements behind the rule held as well. In the $1{,}319{,}760$ pairs of samples on which $\rho$ was
evaluated, $439{,}920$ for each kind of landmarks, the AMRep distance never exceeded MMD and the gap of the squared
distances never exceeded $(\rho_X+\rho_Y)^2$. The median gap was $5\%$ of that bound with cover landmarks and $3$ to
$4\%$ with the others.

\paragraph{Three zones.}
Table~\ref{tab:zones} sorts the cases by their certificate.

\begin{table}[H]
\centering\small
\begin{tabular}{@{}ll rr rr rr@{}}
\toprule
 & & & error & \multicolumn{2}{c}{error (\%)} & closer & same neighbour\\
mean $\rho$ & landmarks & cases & $\le5\%$ & median & largest & than RFF & as often as RFF\\
\midrule
$\rho\le0.15$ & cover & 122 & 122 & 0.021 & 3.4 & 122 & 122\\
 & k-means & 141 & 141 & 0.034 & 4.5 & 141 & 136\\
 & uniform & 129 & 126 & 0.10 & 6.3 & 129 & 125\\
\addlinespace
$0.15<\rho\le0.3$ & cover & 53 & 30 & 3.1 & 17 & 31 & 50\\
 & k-means & 71 & 47 & 2.7 & 28 & 55 & 58\\
 & uniform & 68 & 40 & 2.9 & 25 & 39 & 54\\
\addlinespace
$\rho>0.3$ & cover & 117 & 0 & 33 & 100 & 3 & 56\\
 & k-means & 80 & 6 & 20 & 96 & 4 & 55\\
 & uniform & 95 & 4 & 26 & 98 & 9 & 52\\
\bottomrule

\end{tabular}
\caption{Outcome by certificate. A case is a data set, a split and a landmark set: the greedy cover at
$\gamma\varepsilon^2=1/4$ and farthest-point covers of $64$ to $4{,}096$ landmarks, and $k$-means and uniform landmarks
in the same numbers. Closer than RFF: cases in which AMRep has a smaller error than random Fourier features of the
same length. Same neighbour: cases in which AMRep returns the nearest neighbour of exact MMD for at least as many
queries as random features.}\label{tab:zones}
\end{table}

\noindent Up to $\rho=0.15$, AMRep with cover or $k$-means landmarks was closer to MMD than random features of the
same length in every one of $263$ cases, by a factor of about $170$ in the median, and it returned the nearest
neighbour of exact MMD for at least $84\%$ of the queries. Above $0.3$ random features were closer in $190$ of
the $197$ cases with these two kinds of landmarks. The seven exceptions are three covers of $64$ landmarks on OSULeaf, where both methods are off by more
than $15\%$, three sets of $k$-means landmarks on PLAID, the case described above, and one on Elephant. In between,
AMRep was closer in $86$ of $124$ cases, with a median error of $3\%$ and a largest one of $28\%$. The boundary at
$0.3$ was not fixed in advance; it is read off this table.

\paragraph{Where the rule is met.}
Table~\ref{tab:accept} gives the mean certificate by number of landmarks.

\begin{table}[H]
\centering\small
\begin{tabular}{@{}lr rrrr rrrr@{}}
\toprule
 & & \multicolumn{4}{c}{cover landmarks} & \multicolumn{4}{c}{$k$-means landmarks}\\
data set & $d$ & $64$ & $256$ & $1{,}024$ & $4{,}096$ & $64$ & $256$ & $1{,}024$ & $4{,}096$\\
\midrule
ItalyPower & 2 & 0.45 & \textbf{0.03} & \textbf{$<$0.01} & \textbf{$<$0.01} & 0.20 & \textbf{0.03} & \textbf{0.01} & \textbf{$<$0.01}\\
GunPoint & 2 & \textbf{0.02} & \textbf{$<$0.01} & \textbf{$<$0.01} & \textbf{$<$0.01} & \textbf{0.01} & \textbf{$<$0.01} & \textbf{$<$0.01} & \textbf{$<$0.01}\\
OSULeaf & 2 & 0.44 & \textbf{0.02} & \textbf{$<$0.01} & \textbf{$<$0.01} & 0.17 & \textbf{0.02} & \textbf{0.01} & \textbf{$<$0.01}\\
PLAID & 2 & 0.50 & 0.50 & 0.47 & 0.24 & 0.29 & 0.23 & 0.20 & 0.15\\
BasicMotions & 6 & 0.25 & \textbf{0.05} & \textbf{0.02} & \textbf{0.02} & \textbf{0.09} & \textbf{0.05} & \textbf{0.03} & \textbf{0.02}\\
CorelDogs & 9 & 0.75 & 0.44 & 0.16 & \textbf{0.05} & 0.42 & 0.25 & \textbf{0.12} & \textbf{0.06}\\
Protein & 9 & 0.76 & 0.54 & 0.29 & 0.17 & 0.58 & 0.42 & 0.28 & 0.17\\
JapaneseVowels & 12 & 0.87 & 0.65 & 0.40 & 0.22 & 0.69 & 0.53 & 0.36 & 0.22\\
DigitPatches & 18 & 0.93 & 0.84 & 0.71 & 0.55 & 0.86 & 0.74 & 0.61 & 0.48\\
Birds & 38 & 0.25 & \textbf{0.12} & \textbf{0.06} & \textbf{0.03} & 0.17 & \textbf{0.09} & \textbf{0.05} & \textbf{0.03}\\
Musk1 & 166 & 0.52 & 0.41 & -- & -- & 0.48 & 0.42 & -- & --\\
Musk2 & 166 & 0.35 & 0.24 & 0.17 & \textbf{0.04} & 0.32 & 0.24 & 0.17 & \textbf{0.04}\\
Elephant & 230 & 0.50 & 0.26 & -- & -- & 0.32 & 0.24 & -- & --\\
\bottomrule

\end{tabular}
\caption{Mean certificate of the query samples by number of landmarks, for a farthest-point cover and for
$k$-means landmarks. Bold: at most $0.15$. Musk1 and Elephant have fewer than $1{,}024$ distinct database
observations, and Musk2 has $4{,}096$ in two of the five splits.}\label{tab:accept}
\end{table}

\noindent With at most $4{,}096$ landmarks the rule is met on seven of the thirteen data sets, the same seven for
both kinds of landmarks; $k$-means landmarks meet it with fewer landmarks on BasicMotions and CorelDogs. The seven
are not the data sets with the fewest coordinates: Birds, with $38$, is among them from $256$ landmarks on, and
PLAID, with two, is not. Of the other six, DigitPatches and Musk1 stay above $0.4$, and on them random features
are closer to MMD at every length. Protein, JapaneseVowels, Elephant and PLAID end between $0.15$ and $0.26$. At the
largest length available, AMRep with $k$-means landmarks is closer to MMD than random features on these four as
well, and so on eleven of the thirteen data sets; with cover landmarks it is closer on nine.

\section{Sparse variants and cost}\label{sec:cmp-cost}

\begin{table}[H]
\centering\small
\setlength{\tabcolsep}{4pt}
\begin{tabular}{@{}lr r rr rr rr rr@{}}
\toprule
 & & dense & \multicolumn{2}{c}{threshold $\tau=0.01$} & \multicolumn{2}{c}{local, $b=16$} &
\multicolumn{2}{c}{embedding (ms)} & \multicolumn{2}{c}{comparison ($\mu$s)}\\
data set & $m$ & error & kept & error & stored & error & AMRep & RFF & vectors & exact\\
\midrule
ItalyPower & 251 & 0.0020 & 82\,\% & 0.013 & 129 & 0.0064 & 0.56 & 0.28 & 0.059 & 41\\
GunPoint & 26 & 0.011 & 88\,\% & 0.012 & 27 & 0.011 & 4.6 & 2.6 & 0.17 & 231\\
OSULeaf & 196 & 0.0014 & 87\,\% & 0.0040 & 162 & 0.0037 & 3.6 & 2.4 & 0.092 & 245\\
PLAID & 4096 & 0.078 & 1.5\,\% & 0.078 & 99 & 0.079 & 4.4 & 1.9 & 0.12 & 378\\
BasicMotions & 161 & 0.010 & 97\,\% & 0.0063 & 67 & 0.057 & 4.8 & 1.7 & 0.53 & 132\\
CorelDogs & 1316 & 0.017 & 75\,\% & 0.066 & 56 & 0.066 & 0.18 & 0.054 & 0.041 & 37\\
Protein & 2292 & 0.034 & 92\,\% & 0.040 & 261 & 0.084 & 3.0 & 1.8 & 0.32 & 230\\
JapaneseVowels & 2483 & 0.024 & 91\,\% & 0.021 & 97 & 0.066 & 0.57 & 0.24 & 0.10 & 49\\
DigitPatches & 4096 & 0.34 & 68\,\% & 0.29 & 345 & 0.38 & 0.51 & 0.35 & 0.049 & 48\\
Birds & 34 & 0.14 & 100\,\% & 0.14 & 57 & 0.20 & 0.78 & 0.27 & 0.10 & 53\\
Musk1 & 113 & 0.38 & 91\,\% & 0.38 & 25 & 0.41 & 0.012 & 0.0044 & 0.022 & 41\\
Musk2 & 111 & 0.31 & 100\,\% & 0.31 & 26 & 0.37 & 2.9 & 1.5 & 0.32 & 800\\
Elephant & 131 & 0.30 & 98\,\% & 0.30 & 26 & 0.44 & 0.017 & 0.010 & 0.018 & 50\\
\bottomrule

\end{tabular}
\caption{Sparse variants at the landmark set of Table~\ref{tab:rule}, and cost. Kept: share of the entries of the
unwhitened vector that are not zero after thresholding. Stored: mean number of coefficients of the local projection.
Embedding: time per sample at length $1{,}024$ ($64$ for Musk1 and Elephant). Comparison: time for one Euclidean
distance between two vectors, and for one exact MMD between two samples. Single-threaded NumPy, first
split.}\label{tab:sparse}
\end{table}

\paragraph{Sparse variants.}
On twelve of the thirteen data sets thresholding at $\tau=0.01$ keeps $68$ to $100\%$ of the entries, so there
is little to gain, and on ItalyPower, OSULeaf and CorelDogs it raises the error by a factor of $2.8$ to $6.5$. PLAID
is the case Section~\ref{sec:sparse} was written for: its observations spread over many kernel widths, and $1.5\%$
of the entries are kept at an unchanged error. The local projection stores $25$ to $345$ coefficients per sample,
and its error is between one and $5.5$ times that of the dense vector, more than twice on six data sets. On real
data the sparse variants are therefore a tool for the spread-out case, not a general way to shorten the vectors.

\paragraph{Cost.}
Comparing two embeddings is $250$ to $3{,}200$ times faster than one exact MMD between the two samples, and
embedding a sample costs as much as $0.3$ to $36$ exact comparisons, $12$ in the median. Whenever a sample is
compared with more than a few dozen others, the embedding is the cheaper route. Random features are embedded $1.5$ to $3.3$ times faster than AMRep at the same length, twice in the median. The times are from one
machine and one implementation and are meant as orders of magnitude.

\section{A pool that does not cover the data}\label{sec:cmp-drift}

An embedding with landmarks presupposes a pool of training data that represents what arrives later. This is
tested on the five data sets with at least four classes: a third of the classes is left out when the $1{,}024$
landmarks are built, and the samples of those classes are embedded afterwards.

\begin{table}[H]
\centering\small
\begin{tabular}{@{}llr rrr rrr@{}}
\toprule
 & classes & & \multicolumn{3}{c}{certificate $\rho$} & \multicolumn{3}{c}{error on the left-out classes}\\
data set & left out & $m$ & kept & left out & full pool & AMRep & full pool & RFF\\
\midrule
OSULeaf & 2 of 6 & 1024 & $<0.001$ & $<0.001$ & $<0.001$ & $<10^{-5}$ & $<10^{-5}$ & 0.034\\
PLAID & 4 of 11 & 1024 & 0.42 & 0.48 & 0.53 & 0.56 & 0.62 & 0.025\\
BasicMotions & 2 of 4 & 1024 & 0.02 & 0.05 & 0.02 & 0.0034 & 0.000057 & 0.042\\
JapaneseVowels & 3 of 9 & 1024 & 0.34 & 0.66 & 0.40 & 0.43 & 0.086 & 0.028\\
DigitPatches & 4 of 10 & 1024 & 0.69 & 0.74 & 0.71 & 0.59 & 0.54 & 0.030\\
\bottomrule

\end{tabular}
\caption{Landmarks built without a third of the classes. Certificate: mean $\rho$ of query samples of the classes
that were kept and of those left out, and of the latter when the landmarks come from the full pool. Error: between
query and database samples of the left-out classes, for AMRep with the reduced and with the full pool and for random
features.}\label{tab:drift}
\end{table}

\noindent Where the left-out classes occupy regions of their own, the effect is as expected: on BasicMotions and
JapaneseVowels the certificate of the left-out samples is about twice that of the others, and the mean error is about
$60$ and $5$ times what the full pool gives. On OSULeaf the classes share one region and nothing changes. On PLAID and
DigitPatches the cover of $1{,}024$ landmarks is inadequate with either pool. Random features do not depend on a
pool and stay at $2.5$ to $4.2\%$ throughout. The certificate thus flags the samples that a pool does not
represent, but only where the approximation was adequate to begin with.

\section{Outcome}\label{sec:cmp-verdict}

\begin{itemize}[leftmargin=*]
\item \textbf{The certificate rule held.} With cover and with $k$-means landmarks, a mean certificate of at most
$0.15$ went with an error below $5\%$ in all $263$ cases, and the bounds of Chapter~\ref{ch:guarantees} held in
every pair of samples.
\item \textbf{The certificate also tells which embedding is closer to MMD.} Up to $0.15$ it was AMRep in every
case; above $0.3$ it was random features in $190$ of $197$.
\item \textbf{The size rule failed.} It named the more accurate method in $39$ of $65$ splits. A cover of radius
$\gamma\varepsilon^2=1/4$ can be affordable and too coarse (Birds, Musk2), affordable and of no use for fresh samples
(Musk1, Elephant), or out of reach for two-dimensional data (PLAID). The number of coordinates does not sort the
data sets either.
\item \textbf{$k$-means landmarks reach a given accuracy with fewer landmarks than a cover.} With $64$ landmarks
they were more accurate on all thirteen data sets; with $4{,}096$ the two were within $0.12$ points of error of
each other, except where the cover failed. A cover places landmarks by volume and fails where the data spread
over hundreds of kernel widths.
\item \textbf{The whitening step is essential.} Without it the nearest neighbour of exact MMD is returned for
fewer queries on every data set.
\item \textbf{The sparse variants help only where the data spread over many kernel widths}, which is one data set of
thirteen.
\item \textbf{The landmarks have to come from data that represent the samples.} Without that the certificate
doubles and the error grows $5$ to $60$ times; random features are unaffected.
\item \textbf{The embedding pays off after about a dozen comparisons per sample in the median, and after $36$ at most.}
\item \textbf{Nearest neighbours and classification were less sensitive than the distance.} At the landmark sets of
Table~\ref{tab:rule}, AMRep returned the neighbour of exact MMD more often than random features on eleven data
sets, four of them with the larger error, and the 1-NN accuracy hardly depended on the method. These are
observations.
\end{itemize}
Chapter~\ref{ch:conclusions} turns these findings into conclusions for the use of the method.

\paragraph{Limits of this evidence.}
The threshold of $0.15$ was fixed before the comparison and tested with cover landmarks; the certificates of
$k$-means and uniform landmarks were computed afterwards and held against the same rule. The boundary at $0.3$ and
the preference for $k$-means landmarks are read off these results and have not been tested on other data. Several
data sets are small, and four are series turned into sets of pairs, which is one of many possible choices. The grid
of kernel widths was exhausted at one of its ends on seven data sets. No task consists of rare samples, and none of
the data is network traffic.

\chapter{Conclusions: when to use AMRep}\label{ch:conclusions}

This chapter states what the preceding chapters establish about the use of AMRep: when it is the right way to
compare samples, when it is not, and how to set it up. Each conclusion names its evidence, which is of three kinds:
a theorem of Chapter~\ref{ch:guarantees}, a measurement on the thirteen real data sets of
Chapter~\ref{ch:comparison}, or a measurement on the synthetic data of Chapters~\ref{ch:validation}
and~\ref{ch:dimension}. AMRep means the embedding of Section~\ref{sec:setting} with landmarks that are shared by all
samples. How the landmarks are chosen is one of the conclusions.

\section{The criterion}\label{sec:con-criterion}

Whether AMRep approximates MMD well on given data is told by one number: the mean certificate $\rho$ of samples
that did not contribute landmarks. It is computed from the embeddings alone, without exact MMD and without labels
(Theorem~\ref{thm:cert}). Table~\ref{tab:criterion} says what it meant in the experiments on real data.

\begin{table}[H]
\centering\small
\begin{tabularx}{\textwidth}{@{}l Y >{\raggedright\arraybackslash}p{3.1cm}@{}}
\toprule
Mean $\rho$ of fresh samples & Observed & Conclusion\\
\midrule
$\rho\le0.15$ & Squared distance within $5\%$ of the squared MMD in all $263$ cases. Closer to MMD than random
Fourier features of the same length in every one of them, by a factor of about $170$ in the median. & Use AMRep.\\
\addlinespace
$0.15<\rho\le0.3$ & Median error $3\%$. Closer to MMD than random features in $86$ of $124$ cases. & Add
landmarks if that is affordable; otherwise either method.\\
\addlinespace
$\rho>0.3$ & Median error $31\%$. Random features closer to MMD in $190$ of $197$ cases. & Use random
features.\\
\bottomrule
\end{tabularx}
\caption{The certificate as the criterion for the use of AMRep. A case is a combination of a data set, a split and
a landmark set; the counts are for cover and $k$-means landmarks together and are taken from
Table~\ref{tab:zones}.}\label{tab:criterion}
\end{table}

The threshold of $0.15$ was fixed before the comparison on real data, and the one at $0.3$ was read off its results
(Section~\ref{sec:cmp-cert}). The synthetic experiments agree with both. In the budget experiment of
Section~\ref{sec:budget}, AMRep is closer to MMD than random features in all twelve configurations with
$\rho\le0.28$ and farther in all eighteen with $\rho\ge0.31$, and the accurate cases of
Chapter~\ref{ch:validation} have certificates of $0.05$ to $0.11$.

Two quantities that could be taken for criteria are none.
\begin{itemize}[leftmargin=*]
\item \textbf{The number of coordinates.} Audio segments with $38$ coordinates were accepted with $256$ landmarks,
and appliance signatures with two coordinates were not accepted with a cover of $4{,}096$
(Table~\ref{tab:accept}).
\item \textbf{The size of a cover.} The rule built on it named the more accurate method in $39$ of $65$ splits
(Section~\ref{sec:cmp-rule}). A cover of radius $\gamma\varepsilon^2=1/4$ guarantees a certificate of at most $0.63$
(Corollary~\ref{cor:cover}), which is far from $0.15$. Where the landmarks surround the data, as they do in few
dimensions, the certificate turns out much smaller than this bound; in many dimensions it does not
(Remark~\ref{rem:rates}).
\end{itemize}

The thresholds are empirical: they hold for the samples, kernel widths and distances of these experiments. What is
proved is the bound behind them. For every pair of samples
$\dL^2\le\MMD^2\le\dL^2+(\rho_1+\rho_2)^2$, so the relative error of the squared distance is at most
$(\rho_1+\rho_2)^2/\dL^2$, a number that is computed from the two embeddings and their certificates
(Theorem~\ref{thm:cert}). With cover landmarks the observed error was $5\%$ of the bound $(\rho_1+\rho_2)^2$ in the
median, which is why a certificate of $0.15$ went with errors of a few per cent. Where a guarantee for a particular
pair is needed, the bound is the statement to use, and not the threshold.

The criterion is sufficient and not necessary. A certificate above $0.15$ says that accuracy is not assured, not
that it is absent. It is pessimistic in particular when a few observations of each sample lie far from all
landmarks: with $k$-means landmarks the appliance signatures are approximated to better than $0.1\%$ from
$1{,}024$ landmarks on, while their certificate stays at $0.15$ to $0.20$ (Section~\ref{sec:cmp-cert}). In such a case the
error can be estimated directly, by adding landmarks and comparing the two distances
(Section~\ref{sec:val-bounds}).

\section{When AMRep is the right choice}\label{sec:con-good}

AMRep is the right choice when three conditions hold together.
\begin{enumerate}[leftmargin=*]
\item \textbf{Many samples are compared with one another}, as in nearest-neighbour search, clustering or retrieval.
Embedding a sample cost as much as $12$ exact comparisons in the median ($0.3$ to $36$), and comparing two
embeddings was $250$ to $3{,}200$ times faster than one exact MMD (Section~\ref{sec:cmp-cost}).
\item \textbf{The landmarks can be built from data that represent the samples to come}
(Section~\ref{sec:cmp-drift}).
\item \textbf{The mean certificate of fresh samples is at most $0.15$ at a number of landmarks that is affordable.}
With at most $4{,}096$ landmarks this was reached on seven of the thirteen real data sets
(Table~\ref{tab:accept}; the numbers of landmarks that follow are for $k$-means landmarks): three of the four sets of series taken as sets of consecutive pairs, with $64$ to $256$
landmarks; sensor readings in six dimensions, with $64$; audio segments in $38$ dimensions, with $256$; image
segments in nine dimensions, with $1{,}024$; and one set of molecule conformations in $166$ dimensions, with
$4{,}096$, which is most of its database observations. On synthetic data it was reached in up to five dimensions
with at most $2{,}048$ landmarks (Tables~\ref{tab:gap} and~\ref{tab:budget}).
\end{enumerate}
Under these conditions AMRep gives the following.
\begin{itemize}[leftmargin=*]
\item A squared distance within $5\%$ of the squared MMD, and closer to it than random features of the same length,
in every case observed with cover or $k$-means landmarks (Table~\ref{tab:zones}). With landmarks drawn uniformly
the error reached $6.3\%$ in three cases.
\item A distance that never exceeds MMD (Theorem~\ref{thm:exact}).
\item For every sample a certificate that is stored and updated with the embedding, bounds the error of every pair
the sample enters, and rises towards one for samples that the landmarks do not represent
(Theorem~\ref{thm:cert}, Section~\ref{sec:cmp-drift}).
\item The nearest neighbour of exact MMD for at least $84\%$ of the queries in every such case, and for all queries in the median case (Table~\ref{tab:zones}).
\item Vectors of fixed length that are updated online, merged and indexed with Euclidean tools. Random features
offer the same; the exact estimate and the two-sample tests of Section~\ref{sec:families} do not.
\end{itemize}

\section{When it is not}\label{sec:con-not}

\begin{enumerate}[leftmargin=*]
\item \textbf{One pair of samples, or a decision that needs a calibrated test.} The exact estimate or one of the
tests of Section~\ref{sec:families} is the tool. AMRep has no null distribution, and it underestimates MMD by
construction.
\item \textbf{Data that the affordable number of landmarks does not resolve: a certificate above $0.3$.} Random
features of the same length were then closer to MMD in $190$ of $197$ cases with cover or $k$-means landmarks, and
their error does not depend on
where the data lie. In the experiments this was the case for digit patches in $18$ dimensions at the kernel width
that classifies best ($\rho\ge0.48$ with $4{,}096$ landmarks), for molecule conformations in $166$ dimensions whose
database allows no more than $256$ landmarks ($\rho\ge0.41$), and for isotropic synthetic data from twenty dimensions
on with $2{,}048$ landmarks (Table~\ref{tab:budget}).
\item \textbf{No representative training data, or samples that move away from them.} When a third of the classes
was left out of the landmark pool, the certificate of their samples doubled and the error rose $5$ and $60$ times
on the two data sets where those classes occupy regions of their own; random features were unaffected
(Section~\ref{sec:cmp-drift}). The certificate shows the problem sample by sample. It does not repair it.
\item \textbf{A shorter vector as the goal.} The sparse variants save storage only where each sample touches a
small part of the landmark set, which was the case for one of the thirteen data sets; elsewhere they kept most
entries or lost accuracy (Section~\ref{sec:cmp-cost}).
\end{enumerate}
Between the two thresholds AMRep was closer to MMD in $86$ of $124$ cases, with an error of $3\%$ in the median
and of up to $28\%$. Four real data sets ended there with the largest number of $k$-means landmarks tried: protein
windows ($\rho=0.17$), speech frames ($0.22$), image segments in $230$ dimensions ($0.24$) and appliance signatures
(just above $0.15$). More landmarks are the first thing to try.

A distance that is not close to MMD is not thereby useless. Beyond $\rho=0.15$ the AMRep distance remains a lower
bound on MMD with a valid certificate, and between $\rho=0.15$ and $0.3$ it returned the nearest neighbour of exact MMD at least as often as random
features in $108$ of $124$ cases. The accuracy of a 1-NN classifier hardly depended on the
method at all (Section~\ref{sec:cmp-rule}). These are observations on tasks that were mostly easy, and no rule is
built on them.

\section{How to set it up}\label{sec:con-how}

\begin{enumerate}[leftmargin=*]
\item \textbf{Choose the kernel width for the task}, not for the approximation. The same landmarks were adequate
at one width and too coarse at a narrower one (Table~\ref{tab:digits}).
\item \textbf{Place the landmarks by $k$-means on the training observations.} They reach a given accuracy with
fewer landmarks than a cover: with $64$ landmarks they were more accurate on all thirteen real data sets and with
$256$ on ten, and they met the certificate rule with fewer landmarks on two data sets and with as many on five.
With $4{,}096$ landmarks, a large share of the training observations, a cover was as accurate or better by at
most $0.12$ percentage points of error on nine of eleven data sets (Section~\ref{sec:cmp-landmarks}). $k$-means
landmarks are the default for that reason: they lose nothing that matters where the cover is good and they do not
fail where it does. A cover is the choice when a bound is wanted that holds for every covered sample
before it is seen: each covered observation keeps at least the share $e^{-2\gamma\varepsilon^2}$ of its squared norm
(Section~\ref{sec:error}). That is the case of rare samples, for which~\cite{kohout2018amrep} introduced it and
which no experiment here tests. A cover is the wrong choice when the data spread over hundreds of kernel widths,
because it places landmarks by the volume the data occupy and not by their mass
(Section~\ref{sec:cmp-landmarks}).
\item \textbf{Take the smallest number of landmarks for which the mean certificate of held-out samples is at most
$0.15$.} Finer is not better: a certificate below $n^{-1/2}$ is hidden by the sampling noise of samples with $n$
observations (Theorem~\ref{thm:sampling}), and denser landmarks worsen the conditioning of the kernel matrix
(Theorem~\ref{thm:tradeoff}).
\item \textbf{Keep the whitening step.} Without it the vectors returned the nearest neighbour of exact MMD for
$27$ to $84\%$ of the queries, against $74$ to $100\%$ with it (Section~\ref{sec:cmp-rule}).
\item \textbf{Store the certificate with every embedding and watch it.} A certificate that rises over time says
that the data have moved away from the landmarks.
\item \textbf{Rank neighbours with the plain estimate.} The unbiased variant ranked worse where sample sizes
differ (Remark~\ref{rem:rank}; synthetic data only).
\item \textbf{Leave the sparse variants aside unless each sample touches a small part of the landmark set.} Then
thresholding the kernel values at $0.01$ lost nothing in the cases tried (Sections~\ref{sec:sparse-meas}
and~\ref{sec:cmp-cost}).
\end{enumerate}

\noindent The Python package \texttt{amrep} (\url{https://github.com/honzak88/amrep}) implements this procedure:
landmarks by $k$-means, a cover or a uniform sample, embeddings with their certificates, the choice of the number
of landmarks by the certificate, and running embeddings that are updated and merged.

\section{What these conclusions rest on}\label{sec:con-limits}

The lower bound, the certificate and the bound for a cover are theorems and hold for all data. Everything else is
measured. The real data are thirteen public data sets with one to about a thousand observations per
sample, kernel widths chosen for a nearest-neighbour task and vectors of at most $4{,}096$ numbers. The threshold
of $0.15$ was fixed before those measurements and tested by them; the threshold of $0.3$ and the preference for
$k$-means landmarks were read off the same results and have not been tested on other data. No data set contains
rare samples, none is network traffic, and most of the classification tasks were easy. A test on new data is the
first open problem of Section~\ref{sec:open}.

\chapter{An application revisited, and open problems}\label{ch:outlook}

\section{The example application: network traffic}\label{sec:usecase}

Network traffic is the application for which AMRep was introduced (Section~\ref{sec:origin}). There a sample is a
message set, an embedding is a fingerprint, and a class is the application or server that produced the traffic. The
results of this report bear on that application, and on the statements of~\cite{kohout2018amrep}, as follows.

\begin{itemize}[leftmargin=*]
\item \textbf{Theoretical justification.} \cite{kohout2018amrep} names a strong theoretical justification as the
first advantage of the fingerprint (Section~I there). It can now be stated precisely: the AMRep distance is the MMD
of the mean embeddings projected on the landmark span, a lower bound on MMD with the explicit error of
Theorems~\ref{thm:exact}--\ref{thm:apriori}.
\item \textbf{Error of the approximation.} Equation~(9) of~\cite{kohout2018amrep} states the approximation without
an error term. The sandwich $\dL^2\le\MMD^2\le\dL^2+(\rho_1+\rho_2)^2$ supplies one, and $\rho$, computed for the
parameters selected in an experiment, says how close the fingerprints of that experiment are to MMD.
\item \textbf{Construction of $\cL$.} The cover is justified by Corollary~\ref{cor:cover} as the construction that
leaves no covered message set unrepresented, which is what the paper wants it for, rare events. The
density-following alternative is justified by the quantisation bound of Theorem~\ref{thm:apriori}; on the real data
of Chapter~\ref{ch:comparison} it needed fewer landmarks for the same accuracy, and none of those data test rare
samples.
\item \textbf{Choice of $\varepsilon$ and $\gamma$.} Whether the fingerprints of an experiment approximate MMD is told
by $\rho$ and not by $\gamma\varepsilon^2$. The grids of Section~VI-A of~\cite{kohout2018amrep} span
$\gamma\varepsilon^2$ from $0.0625$ to $64$ (to $400$ for Any-F), and at one value of $\gamma\varepsilon^2$ the
certificate differed by an order of magnitude between data sets (Table~\ref{tab:rule}). Once $\gamma$ is chosen for
the task, $\varepsilon$ has one job, to bring $\rho$ below its target, so the two-dimensional grid search can be
replaced by a choice of $\gamma$ followed by the largest $\varepsilon$ that meets the target.
\item \textbf{Conditions of use.} Chapter~\ref{ch:conclusions} applies as it stands: many message sets that are
compared with one another, landmarks built from traffic that represents what will be seen, and $\rho$ reported with
the results. Traffic changes over time, so the certificate of new message sets is the quantity to monitor
(Section~\ref{sec:cmp-drift}).
\item \textbf{The metric property.} \cite{kohout2018amrep} recalls that MMD with a characteristic kernel defines a
metric. For the approximation the corresponding statement is Proposition~\ref{prop:pseudo}: a pseudo-metric with a
tolerance of $2\eta(\gamma\varepsilon^2)$.
\item \textbf{The i.i.d.\ assumption.} \cite{kohout2018amrep} treats the messages of a set as i.i.d.\ realisations
of a random variable. By Remark~\ref{rem:iid} the assumption is not needed: the embedding of a sample estimates the
embedding of the position-averaged distribution of its observations, and independence governs only the rate.
\item \textbf{The estimate of MMD.} Equation~(1) of~\cite{kohout2018amrep} is the biased estimate.
Proposition~\ref{prop:size} and Remark~\ref{rem:rank} say why it is the one to keep for ranking neighbours.
\item \textbf{Sparsity of $\varphi(\mu)$.} \cite{kohout2018amrep} stores the vector $\varphi(\mu)$ because most of
its components are zero or small. Such vectors arise for large $\gamma\varepsilon^2$, where the approximation of MMD
is loose, or for data that spread over many kernel widths (Section~\ref{sec:sparse}); whether they come with an
accurate approximation is told by $\rho$.
\item \textbf{Cholesky convention.} Equation~(9) of~\cite{kohout2018amrep} corresponds to the factorisation
$K=L^\top L$, while the text there states $K=LL^\top$ (Remark~\ref{rem:chol}). The final form in terms of $K^{-1}$
is not affected.
\item \textbf{Prior work.} The feature map is that of the efficient match kernel~\cite{bo2009emk}, which
\cite{kohout2018amrep} does not cite, and the estimator is the Nystr\"om mean embedding analysed later
in~\cite{chatalic2022nystrom} (Section~\ref{sec:standing}).
\end{itemize}

\section{Open problems}\label{sec:open}

\begin{itemize}[leftmargin=*]
\item \textbf{The conclusions of Chapter~\ref{ch:conclusions}.} The threshold $\rho\le0.15$ was fixed in advance
and held. The boundary at $\rho=0.3$ and the preference for $k$-means landmarks were read off the same thirteen
data sets and need a test on other data. No experiment contained rare samples, the case for which the cover was
introduced.
\item \textbf{A priori rate in dense regions.} Corollary~\ref{cor:cover} is worst-case sharp but pessimistic where
landmarks surround the data (Remark~\ref{rem:rates}). The author knows of no bound on the projection error for an
$\varepsilon$-cover of a data set, as opposed to a domain, in terms of its fill distance.
\item \textbf{Lower bound on $\lambda_{\min}(K)$} for $\varepsilon$-separated landmarks, which would turn
Theorem~\ref{thm:tradeoff} into a two-sided statement; bounds of this kind exist for radial basis
functions~\cite{schaback1995error}.
\item \textbf{Probabilistic guarantee for pooled landmarks.} The bound of~\cite{chatalic2025permutation} for
leverage-score landmarks has not been transferred to a landmark set pooled over many samples, which would give
embeddings of the AMRep kind with a landmark count tied to the effective dimension.
\item \textbf{Landmark constructions at equal $m$.} Chapter~\ref{ch:comparison} compares covers, uniform samples and
$k$-means centres. Landmarks learned by minimising the reconstruction error~\cite{bo2009emk} and leverage-score
landmarks were not part of it.
\item \textbf{Deterministic features.} Quadrature features~\cite{dao2017quadrature}, the natural low-dimensional
competitor of the cover, were not part of the comparisons made here.
\item \textbf{Ranking with unequal sample sizes.} Remark~\ref{rem:rank} rests on synthetic evidence. The effect is
untested on real data in which the sample size depends on the class, as it does in traffic, where the length of a
flow depends on the application.
\item \textbf{Dependence within samples.} The effective sample size $n_{\mathrm{eff}}$ of real sequential data, such
as the packets of a flow, is unknown.
\item \textbf{Sparse variants.} The bound of Proposition~\ref{prop:local} uses the nearest landmark only; a bound
that improves with the number of landmarks kept per observation is missing. Thresholding combined with a
regularised or local whitening step, which would remove the factor $\lambda_{\min}(K)^{-1/2}$ of
Proposition~\ref{prop:threshold}, has not been analysed, and neither has an index for the distance
$d_{\mathrm{loc}}$ in its sparse form.
\item \textbf{Operating point in the traffic application.} $\rho$ for the selected $(\varepsilon,\gamma)$ of the
experiments of~\cite{kohout2018amrep}, and the $k$-NN comparison with exact MMD and with $\varphi$ alone on real
flows, need the data.
\end{itemize}

\section{Further work}\label{sec:further}

Two studies are outside the scope of this report.

\begin{itemize}[leftmargin=*]
\item \textbf{Numerical stability.} The regularisation of $K$ is covered in principle by Remark~\ref{rem:cert}(c),
and Theorem~\ref{thm:tradeoff} says why it is needed. How the regularisation should be chosen in practice, and what
it does to the certificate, has not been studied.
\item \textbf{Evaluation on network traffic.} Chapter~\ref{ch:comparison} compares the methods on thirteen public
data sets, none of which is network traffic. A case study on traffic, on public data in place of the proprietary
sets of~\cite{kohout2018amrep}, would have to separate the representation from the classifier, group the splits by
the source of the samples (in traffic, by user and day), tune inside the training folds, and report the spread over
repetitions.
\end{itemize}

\bibliographystyle{plainnat}
\bibliography{references}

\begin{thebibliography}{28}
\providecommand{\natexlab}[1]{#1}
\providecommand{\url}[1]{\texttt{#1}}
\expandafter\ifx\csname urlstyle\endcsname\relax
  \providecommand{\doi}[1]{doi: #1}\else
  \providecommand{\doi}{doi: \begingroup \urlstyle{rm}\Url}\fi

\bibitem[Bagnall et~al.(2018)Bagnall, Dau, Lines, Flynn, Large, Bostrom,
  Southam, and Keogh]{bagnall2018uea}
Anthony Bagnall, Hoang~Anh Dau, Jason Lines, Michael Flynn, James Large, Aaron
  Bostrom, Paul Southam, and Eamonn Keogh.
\newblock The {UEA} multivariate time series classification archive, 2018.
\newblock \emph{arXiv preprint arXiv:1811.00075}, 2018.
\newblock \doi{10.48550/arXiv.1811.00075}.

\bibitem[Bo and Sminchisescu(2009)]{bo2009emk}
Liefeng Bo and Cristian Sminchisescu.
\newblock Efficient match kernel between sets of features for visual
  recognition.
\newblock In \emph{Advances in Neural Information Processing Systems}, 2009.
\newblock URL
  \url{https://proceedings.neurips.cc/paper_files/paper/2009/file/4daa3db355ef2b0e64b472968cb70f0d-Paper.pdf}.

\bibitem[Briggs et~al.(2012)Briggs, Lakshminarayanan, Neal, Fern, Raich,
  Hadley, Hadley, and Betts]{briggs2012birds}
Forrest Briggs, Balaji Lakshminarayanan, Lawrence Neal, Xiaoli~Z. Fern, Raviv
  Raich, Sarah J.~K. Hadley, Adam~S. Hadley, and Matthew~G. Betts.
\newblock Acoustic classification of multiple simultaneous bird species: A
  multi-instance multi-label approach.
\newblock \emph{The Journal of the Acoustical Society of America}, 131\penalty0
  (6):\penalty0 4640--4650, 2012.
\newblock \doi{10.1121/1.4707424}.

\bibitem[Chatalic et~al.(2022)Chatalic, Schreuder, Rudi, and
  Rosasco]{chatalic2022nystrom}
Antoine Chatalic, Nicolas Schreuder, Alessandro Rudi, and Lorenzo Rosasco.
\newblock Nystr{\"o}m kernel mean embeddings.
\newblock In \emph{International Conference on Machine Learning}, 2022.
\newblock \doi{10.48550/arXiv.2201.13055}.

\bibitem[Chatalic et~al.(2025)Chatalic, Letizia, Schreuder, and
  Rosasco]{chatalic2025permutation}
Antoine Chatalic, Marco Letizia, Nicolas Schreuder, and Lorenzo Rosasco.
\newblock A scalable {N}ystr{\"o}m-based kernel two-sample test with
  permutations.
\newblock \emph{arXiv preprint arXiv:2502.13570}, 2025.
\newblock \doi{10.48550/arXiv.2502.13570}.

\bibitem[Cheng et~al.(2019)Cheng, Cloninger, and Coifman]{cheng2019anisotropic}
Xiuyuan Cheng, Alexander Cloninger, and Ronald~R. Coifman.
\newblock Two-sample statistics based on anisotropic kernels.
\newblock \emph{Information and Inference: A Journal of the IMA}, 9\penalty0
  (3):\penalty0 677--719, 2019.
\newblock \doi{10.1093/imaiai/iaz018}.

\bibitem[Choi and Kim(2024)]{choi2024rff}
Ikjun Choi and Ilmun Kim.
\newblock Computational-statistical trade-off in kernel two-sample testing with
  random {F}ourier features.
\newblock \emph{arXiv preprint arXiv:2407.08976}, 2024.
\newblock \doi{10.48550/arXiv.2407.08976}.

\bibitem[Chwialkowski et~al.(2015)Chwialkowski, Ramdas, Sejdinovic, and
  Gretton]{chwialkowski2015fast}
Kacper Chwialkowski, Aaditya Ramdas, Dino Sejdinovic, and Arthur Gretton.
\newblock Fast two-sample testing with analytic representations of probability
  measures.
\newblock In \emph{Advances in Neural Information Processing Systems}, 2015.
\newblock \doi{10.48550/arXiv.1506.04725}.

\bibitem[Cloninger(2018)]{cloninger2018reference}
Alexander Cloninger.
\newblock Bounding the error from reference set kernel maximum mean
  discrepancy.
\newblock \emph{arXiv preprint arXiv:1812.04594}, 2018.
\newblock \doi{10.48550/arXiv.1812.04594}.

\bibitem[Dao et~al.(2017)Dao, De~Sa, and R{\'e}]{dao2017quadrature}
Tri Dao, Christopher De~Sa, and Christopher R{\'e}.
\newblock Gaussian quadrature for kernel features.
\newblock In \emph{Advances in Neural Information Processing Systems}, 2017.
\newblock \doi{10.48550/arXiv.1709.02605}.

\bibitem[Dau et~al.(2019)Dau, Bagnall, Kamgar, Yeh, Zhu, Gharghabi,
  Ratanamahatana, and Keogh]{dau2019ucr}
Hoang~Anh Dau, Anthony Bagnall, Kaveh Kamgar, Chin-Chia~Michael Yeh, Yan Zhu,
  Shaghayegh Gharghabi, Chotirat~Ann Ratanamahatana, and Eamonn Keogh.
\newblock The {UCR} time series archive.
\newblock \emph{IEEE/CAA Journal of Automatica Sinica}, 6\penalty0
  (6):\penalty0 1293--1305, 2019.
\newblock \doi{10.1109/JAS.2019.1911747}.

\bibitem[Dietterich et~al.(1997)Dietterich, Lathrop, and
  Lozano-P{\'e}rez]{dietterich1997mil}
Thomas~G. Dietterich, Richard~H. Lathrop, and Tom{\'a}s Lozano-P{\'e}rez.
\newblock Solving the multiple instance problem with axis-parallel rectangles.
\newblock \emph{Artificial Intelligence}, 89\penalty0 (1--2):\penalty0 31--71,
  1997.
\newblock \doi{10.1016/S0004-3702(96)00034-3}.

\bibitem[Domingo-Enrich et~al.(2023)Domingo-Enrich, Dwivedi, and
  Mackey]{domingo2023ctt}
Carles Domingo-Enrich, Raaz Dwivedi, and Lester Mackey.
\newblock Compress then test: Powerful kernel testing in near-linear time.
\newblock In \emph{International Conference on Artificial Intelligence and
  Statistics}, 2023.
\newblock \doi{10.48550/arXiv.2301.05974}.

\bibitem[Gretton et~al.(2012)Gretton, Borgwardt, Rasch, Sch{\"o}lkopf, and
  Smola]{gretton2012kernel}
Arthur Gretton, Karsten~M. Borgwardt, Malte~J. Rasch, Bernhard Sch{\"o}lkopf,
  and Alexander Smola.
\newblock A kernel two-sample test.
\newblock \emph{Journal of Machine Learning Research}, 13:\penalty0 723--773,
  2012.
\newblock URL
  \url{https://www.jmlr.org/papers/volume13/gretton12a/gretton12a.pdf}.

\bibitem[Jitkrittum et~al.(2016)Jitkrittum, Szab{\'o}, Chwialkowski, and
  Gretton]{jitkrittum2016interpretable}
Wittawat Jitkrittum, Zolt{\'a}n Szab{\'o}, Kacper Chwialkowski, and Arthur
  Gretton.
\newblock Interpretable distribution features with maximum testing power.
\newblock In \emph{Advances in Neural Information Processing Systems}, 2016.
\newblock \doi{10.48550/arXiv.1605.06796}.

\bibitem[Kanagawa et~al.(2020)Kanagawa, Sriperumbudur, and
  Fukumizu]{kanagawa2020convergence}
Motonobu Kanagawa, Bharath~K. Sriperumbudur, and Kenji Fukumizu.
\newblock Convergence analysis of deterministic kernel-based quadrature rules
  in misspecified settings.
\newblock \emph{Foundations of Computational Mathematics}, 20\penalty0
  (1):\penalty0 155--194, 2020.
\newblock \doi{10.1007/s10208-018-09407-7}.

\bibitem[Karvonen et~al.(2021)Karvonen, Oates, and
  Girolami]{karvonen2021integration}
Toni Karvonen, Chris~J. Oates, and Mark Girolami.
\newblock Integration in reproducing kernel {H}ilbert spaces of {G}aussian
  kernels.
\newblock \emph{Mathematics of Computation}, 90\penalty0 (331):\penalty0
  2209--2233, 2021.
\newblock \doi{10.1090/mcom/3659}.

\bibitem[Kohout(2019)]{kohout2019thesis}
Jan Kohout.
\newblock \emph{Representation of Communication in Computer Networks Security}.
\newblock PhD thesis, Czech Technical University in Prague, Faculty of
  Electrical Engineering, 2019.
\newblock URL
  \url{https://dspace.cvut.cz/bitstream/handle/10467/85706/F3-D-2019-Kohout-Jan-phd_thesis.pdf}.

\bibitem[Kohout and Pevn{\'y}(2018)]{kohout2018amrep}
Jan Kohout and Tom{\'a}{\v{s}} Pevn{\'y}.
\newblock Network traffic fingerprinting based on approximated kernel
  two-sample test.
\newblock \emph{IEEE Transactions on Information Forensics and Security},
  13\penalty0 (3):\penalty0 788--801, 2018.
\newblock \doi{10.1109/TIFS.2017.2768018}.

\bibitem[Liu et~al.(2011)Liu, Wang, and Liu]{liu2011defense}
Lingqiao Liu, Lei Wang, and Xinwang Liu.
\newblock In defense of soft-assignment coding.
\newblock In \emph{2011 International Conference on Computer Vision}, pages
  2486--2493, 2011.
\newblock \doi{10.1109/ICCV.2011.6126534}.

\bibitem[Rieger and Zwicknagl(2010)]{rieger2010sampling}
Christian Rieger and Barbara Zwicknagl.
\newblock Sampling inequalities for infinitely smooth functions, with
  applications to interpolation and machine learning.
\newblock \emph{Advances in Computational Mathematics}, 32:\penalty0 103--129,
  2010.
\newblock \doi{10.1007/s10444-008-9089-0}.

\bibitem[Schaback(1995)]{schaback1995error}
Robert Schaback.
\newblock Error estimates and condition numbers for radial basis function
  interpolation.
\newblock \emph{Advances in Computational Mathematics}, 3:\penalty0 251--264,
  1995.
\newblock \doi{10.1007/BF02432002}.

\bibitem[Schrab et~al.(2022)Schrab, Kim, Guedj, and
  Gretton]{schrab2022incomplete}
Antonin Schrab, Ilmun Kim, Benjamin Guedj, and Arthur Gretton.
\newblock Efficient aggregated kernel tests using incomplete {U}-statistics.
\newblock In \emph{Advances in Neural Information Processing Systems}, 2022.
\newblock \doi{10.48550/arXiv.2206.09194}.

\bibitem[Sutherland and Schneider(2015)]{sutherland2015error}
Danica~J. Sutherland and Jeff Schneider.
\newblock On the error of random {F}ourier features.
\newblock In \emph{Conference on Uncertainty in Artificial Intelligence}, 2015.
\newblock \doi{10.48550/arXiv.1506.02785}.

\bibitem[Sutherland et~al.(2016)Sutherland, Oliva, P{\'o}czos, and
  Schneider]{sutherland2016linear}
Danica~J. Sutherland, Junier~B. Oliva, Barnab{\'a}s P{\'o}czos, and Jeff
  Schneider.
\newblock Linear-time learning on distributions with approximate kernel
  embeddings.
\newblock In \emph{AAAI Conference on Artificial Intelligence}, pages
  2073--2079, 2016.
\newblock \doi{10.48550/arXiv.1509.07553}.

\bibitem[Wang et~al.(2010)Wang, Yang, Yu, Lv, Huang, and Gong]{wang2010llc}
Jinjun Wang, Jianchao Yang, Kai Yu, Fengjun Lv, Thomas Huang, and Yihong Gong.
\newblock Locality-constrained linear coding for image classification.
\newblock In \emph{2010 IEEE Computer Society Conference on Computer Vision and
  Pattern Recognition}, pages 3360--3367, 2010.
\newblock \doi{10.1109/CVPR.2010.5540018}.

\bibitem[Zaremba et~al.(2013)Zaremba, Gretton, and Blaschko]{zaremba2013btest}
Wojciech Zaremba, Arthur Gretton, and Matthew Blaschko.
\newblock B-tests: Low variance kernel two-sample tests.
\newblock In \emph{Advances in Neural Information Processing Systems}, 2013.
\newblock \doi{10.48550/arXiv.1307.1954}.

\bibitem[Zhao and Meng(2015)]{zhao2015fastmmd}
Ji~Zhao and Deyu Meng.
\newblock {FastMMD}: Ensemble of circular discrepancy for efficient two-sample
  test.
\newblock \emph{Neural Computation}, 27\penalty0 (6):\penalty0 1345--1372,
  2015.
\newblock \doi{10.1162/NECO_a_00732}.

\end{thebibliography}

\end{document}